\documentclass[a4paper,fleqn]{cas-sc}
\hypersetup{pdfauthor={}}

\usepackage[utf8]{inputenc}
\usepackage[american]{babel}
\usepackage{csquotes}
\usepackage[style=apa,backend=biber,natbib=true,sortcites=true]{biblatex}
\DeclareSourcemap{%
  \maps[datatype=bibtex]{%
    \map{%
      \step[fieldset=abstract, null]
      \step[fieldset=annote, null]
      \step[fieldset=annotation, null]
      \step[fieldset=file, null]
    }%
  }%
}
\let\cite\parencite

\makeatletter
\@ifundefined{insert@pcolumn}{\let\insert@pcolumn\insert@column}{}
\makeatother

\usepackage{adjustbox}
\usepackage{float}
\usepackage{subcaption}
\usepackage{enumitem}
\usepackage{longtable}

\let\WriteBookmarks\relax

\definecolor{grey}{rgb}{0.3,0.3,0.3}
\colorlet{teal}{Teal}

\newcommand{\best}[1]{\cellcolor{blue!15}#1}

\newcommand{\good}[1]{\cellcolor{grey!15}#1}
\newcommand{\bestb}[1]{\cellcolor{blue!15}\textbf{#1}}

\newcommand{\DatasetAnaCredit}{\textsc{AnaCredit}\xspace}
\newcommand{\DatasetCredit}{\textsc{CR}\xspace}
\newcommand{\DatasetBalanceSheet}{\textsc{Balance}\xspace}
\newcommand{\DatasetFinancialRatios}{\textsc{Ratios}\xspace}
\newcommand{\DatasetAttributes}{\textsc{Attributes}\xspace}
\newcommand{\pd}{\textbf{probabilityOfDefault}\xspace}

\ExplSyntaxOn
\RenewDocumentCommand \printorcid { }
{
  \seq_if_empty:NF \g_stm_orcid_seq
  {
    \group_begin:
    \tex_let:D \thefootnote \relax \footnotetext
    {
      \raggedright
      \textsc{orcid}(s):\c_space_token
      \seq_use:Nn \g_stm_orcid_seq { ;~ }
    }
    \group_end:
  }
}
\ExplSyntaxOff

\begin{document}
\let\WriteBookmarks\relax

\shorttitle{Before the Fall: Large-Scale Prediction of Bankruptcy and Default from Heterogeneous Data}
\shortauthors{Cino et al.}

\title[mode=title]{Before the Fall: Large-Scale Prediction of Bankruptcy and Default from Heterogeneous Data}

\author[1]{Loris Cino}
\cormark[1]
\ead{cino@diag.uniroma1.it}
\credit{Methodology, Software, Visualization, Writing -- original draft, Writing -- review and editing}

\author[2]{Stefano Piersanti}
\credit{Conceptualization, Data curation, Investigation, Writing -- original draft}

\author[1]{Aris Anagnostopoulos}
\credit{Methodology, Project administration, Resources, Supervision, Validation, Writing -- review and editing}

\affiliation[1]{organization={Department of Computer, Control, and Management Engineering (DIAG), Sapienza University of Rome},
            addressline={Via Ariosto 25},
            city={Rome},
            postcode={00185},
            state={RM},
            country={Italy}}

\affiliation[2]{organization={Bank of Italy},
            addressline={Via Nazionale 91},
            city={Rome},
            postcode={00184},
            state={RM},
            country={Italy}}

\cortext[1]{Corresponding author}

\newwrite\abstractfile
\immediate\openout\abstractfile=\jobname.abs
\immediate\write\abstractfile{\string

Predicting corporate financial distress is a critical task for 
financial institutions, supervisors, and policymakers. In this study, 
we develop a comprehensive machine learning framework to forecast both bankruptcy and default one year ahead—two distinct events that are too often confused. 
We use data on Italian firms from heterogeneous sources, including 
balance-sheet variables, financial ratios, granular credit information, 
and firm-level attributes over the period 2010--2024. 
In doing so, we construct a large-scale dataset of over 5.3 million 
firm-year observations.
To the best of our knowledge, the dataset of our study has the richest set of predictors used in this domain to date.

A primary objective of this work is to 
determine the optimal types of data required to predict each 
financial distress event. Our results show that bankruptcy 
prediction relies heavily on balance-sheet information, 
whereas default is better predicted using credit-related data. 
Nevertheless, integrating all data 
significantly improves model performance for both tasks.

We evaluate a wide range of models, including 
machine learning algorithms, AutoML frameworks (e.g., AutoGluon), 
neural networks specifically tailored for tabular data (e.g., RealMLP), 
and tabular foundation models (e.g., TabPFN). CatBoost 
emerges as a robust and highly reliable solution, 
being only slightly outperformed by AutoGluon. 
Crucially, although high ROC-AUC scores (0.9188 for 
bankruptcy; 0.9464 for default) suggest strong performance, 
class-imbalance-sensitive metrics like PR-AUC (0.1839 and 0.4079, 
respectively) reveal substantial room for improvement.

A SHAP-based explainable AI analysis provides deeper interpretability, 
revealing distinct feature-importance patterns and 
task-specific drivers that reflect the intrinsic differences 
of each task. Finally, we compare our models 
against the \emph{probability of default}, a score currently employed by 
banks, demonstrating that our approach captures additional, 
non-redundant signals that can substantially enhance existing 
risk-assessment practices.

}
\immediate\closeout\abstractfile


\begin{keywords}
Bankruptcy prediction \sep
Default prediction \sep
Machine learning \sep
Credit risk \sep
Financial distress \sep
Explainability
\end{keywords}

\maketitle

\section{Introduction}

Predicting companies' financial distress is essential for 
financial institutions seeking to mitigate credit losses,
investors willing to invest in healthy firms, 
managers monitoring their own companies, and other
companies checking their suppliers' status or deciding to grant
commercial payment delays to their customers~\cite{Ciampi2018}.
Such distress can trigger a cascade effect, disrupting supply 
chains, reducing consumer confidence, and ultimately leading
to broader economic instability. 
The 2008 financial crisis exemplifies how the collapse of major institutions 
can have global repercussions~\cite{Shi2019}. 
According to S\&P Global Market Intelligence~\cite{SPGlobal2025}, in 2024 the number of U.S. corporate
bankruptcies
reached its highest level since 2010, 
with 694 of the public and private companies it covers filing for bankruptcy, a 9\% increase from 2023. 
The recent surge in 
corporate bankruptcies underscores the urgency of effective prediction models.


There is no universal definition for financial distress~\cite{Shi2019}:
\citet{Altman2005} delineate four primary terms used to characterize
unsuccessful businesses (\emph{failure}, \emph{insolvency},
\emph{default}, and \emph{bankruptcy}), and this study focuses on the last two,
which represent the most critical, objectively observable, and
operationally well-defined forms of corporate distress.
\emph{Bankruptcy} may refer to a negative net worth situation or to a formal
legal proceeding (e.g., Chapter 11 in the United States\footnote{Chapter
11 of Title 11 of the United States Code (11 U.S.C. \S\S\
1101--1195).})~\cite{Shi2019, Kuizinien2022};
this work adopts the latter definition, adapting it to Italian law.
\emph{Default} occurs when a business fails to meet a
contractual obligation, such as missing a loan repayment.
In this work, we rely on the \emph{adjusted default}, the official and well 
documented classification
adopted by the Bank of Italy.
Unlike the default definition of the EU prudential framework (CRR,
Art.~178),\footnote{Regulation (EU) No 575/2013 of the European
Parliament and of the Council of 26 June 2013 on prudential
requirements for credit institutions and investment firms (CRR),
Art.~178.}
which is applied by each institution to its own exposures, adjusted default relies on
the Central Credit Register, which aggregates the exposures of a firm across all
lending institutions.
For more details on the concepts of bankruptcy and default that we use in
this work, see Appendix~\ref{app:bankruptcy-default}.

It is natural to expect that, very often, banking default precedes
bankruptcy. In some cases, forecasting early signs of financial distress
can be of great practical interest because it is still possible to recover the 
company~\cite{Grice2001,Lin2012,Gupta2018b}. Thus, a study of the
relationship between banking default and bankruptcy is of high interest.
Yet, to the best of our knowledge, such a study is not present in the
literature, mainly because data on companies' default are rarely
available~\cite{Lin2012}.

\begin{figure}[htbp]
\centering
\subcaptionbox{Survival rate within 5 years of companies (defaulted, not defaulted, overall) (years 2010--2018).}
{\includegraphics[height=5cm]{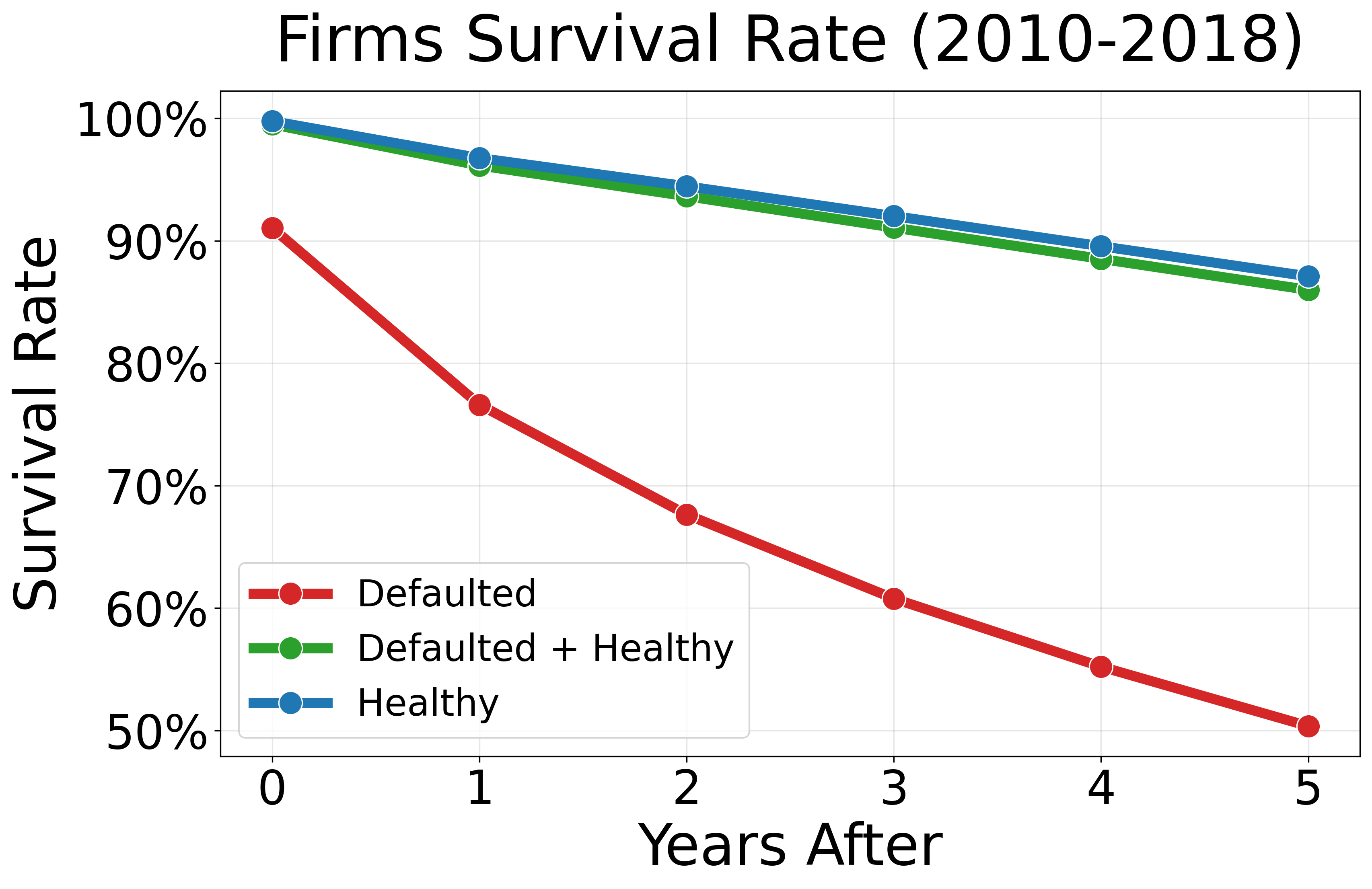}}
\hfill 
\subcaptionbox{Percentage of previous default among companies that went bankrupt or not (years 2010--2024).}
{\includegraphics[height=5cm]{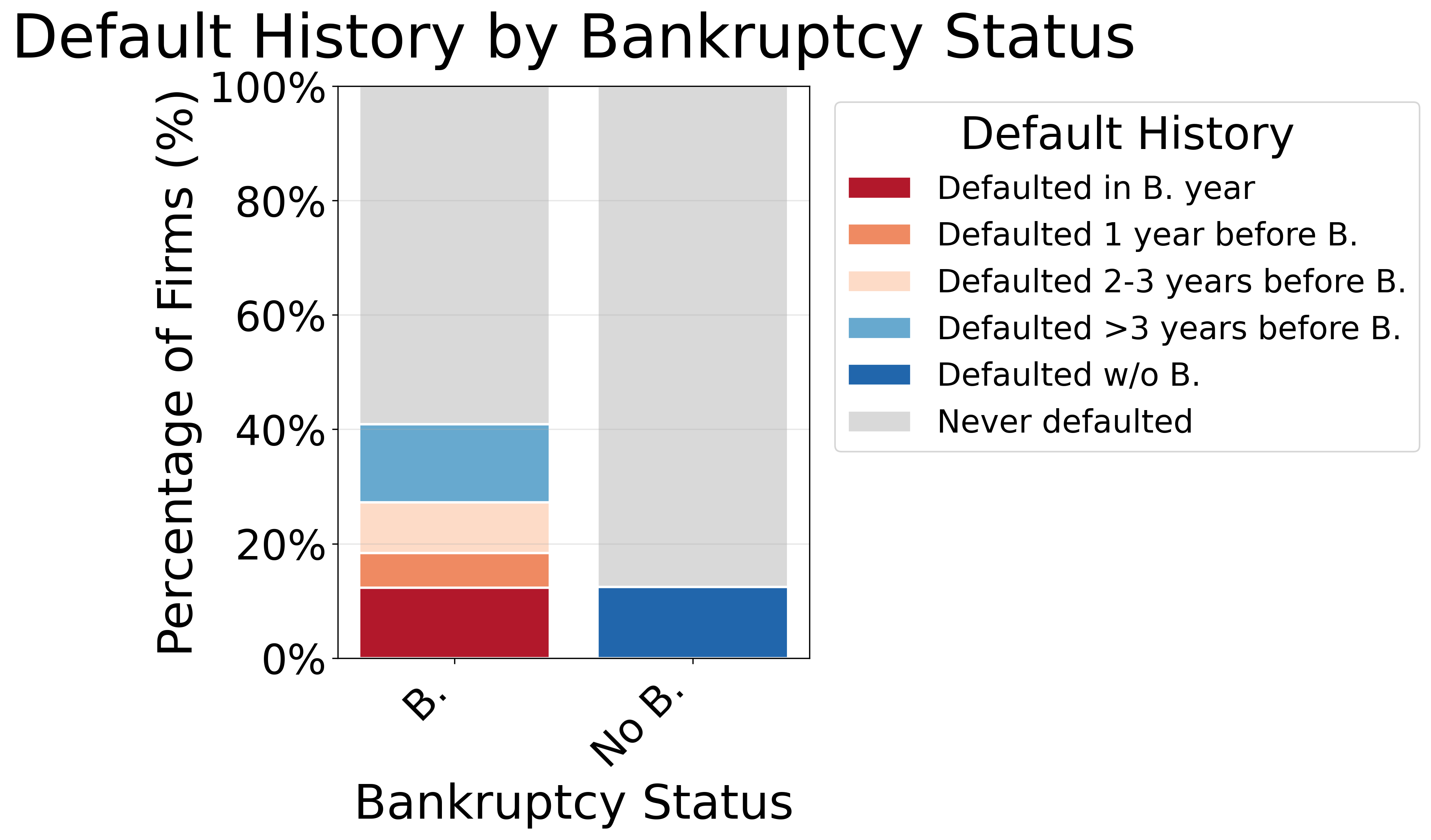}}
\caption{Relationship between adjusted default and bankruptcy.\label{fig:default-bankruptcy}}
\end{figure}

We perform such an analysis in our data (see Section~\ref{sec:data}).
Indeed, default often precedes bankruptcy.
For instance (see Figure~\ref{fig:default-bankruptcy}), we observe that
among the companies that defaulted during 2010--2018, about $50\%$ of
them went bankrupt within the next 5 years,
whereas this number is only around $14\%$ if we observe all the companies.
Analogously, if we observe the companies that went bankrupt during
2010--2024, $41\%$ of them had defaulted before or in the year of bankruptcy; instead, among the
companies that did not go bankrupt, only $12\%$ had defaulted in the
past. This indicates that entering default is strongly associated with a higher risk of
future bankruptcy. Nevertheless, default is neither necessary nor sufficient: about half of the defaulted firms survive at least five years, and almost $60\%$ of the bankrupt firms had never defaulted.
To the best of our knowledge, this relationship has received little attention in the literature.

Predicting default or bankruptcy represents a multifaceted challenge that arises 
from both economic and data-related considerations. On the economic side, 
financial distress is inherently complex, as it can result from a combination 
of factors such as poor managerial decisions, adverse market dynamics, 
regulatory interventions, and unforeseen external shocks~\cite{Kirkos2012, Boisjoly1976CorporateCT}. 
In addition, the drivers of distress evolve over time, requiring predictive
models to remain adaptive to changing macroeconomic conditions~\cite{Safi2022}.
From a data-science perspective, the task is complicated by the limited quality 
and availability of firm-level information~\cite{Aljawazneh2021}, the strong 
class imbalance caused by the relative rarity of financially distressed firms 
compared to healthy ones, and the frequent occurrence of missing values 
and outliers in financial datasets. These challenges jointly contribute
to making the design of robust and generalizable predictive models 
particularly demanding.

These limitations are more evident when only \emph{financial ratios} are used as
predictors. (Financial ratios are the main variables that have
been used historically in the financial literature for predicting
distress; see Section~\ref{subsubsec:dataset-balance}).
Relying only on financial ratios is limiting: they are retrospective,
computed on annual statements, and do not capture external shocks.
For this reason, one of the main directions in the recent literature is the inclusion of diversified 
data sources as model variables to improve classification accuracy~\cite{Ciampi2021}.

Although the importance of a multi-faceted view of firms for 
corporate distress prediction is well known~\cite{duJardin2009}, the
majority of studies remain constrained by their reliance on a single 
data source or by their focus on a single type of financial event~\cite{Kuizinien2022}. 
As a result, it is still unclear what specific types of information 
most effectively enhance predictive performance. 

After financial ratios, the second most common information included comes 
from market data~\cite{Beaver2012}.
Because our analysis focuses on the Italian economic landscape—which is predominantly 
characterized by unlisted enterprises—traditional market variables are largely 
unavailable. Consequently, our approach leverages credit data (sometimes referred to as \emph{payment behavior})~\cite{Altman2010} as an objective and 
timely substitute for market signals, 
complementing balance-sheet information.
However, in recent works credit information is not detailed; most of the 
time it includes only dummy features. 
Further investigation of the effect of including granular credit information is
necessary~\cite{Ciampi2021}. 

The definition of financial distress and the underlying data are only 
two of the aspects that differentiate studies in this broad field, 
which spans several related yet distinct areas.
Intuitively, the factors driving the failure of
a small car-parts shop in a small Italian town are likely to be very 
different from those related to the default of a large technology company in
New York City.
More generally, firms' characteristics such as economic sectors~\cite{Grice2001,Gupta2018b,Ciampi2021}, 
country~\cite{Altman2010, Filipe2016}, size~\cite{Altman2007,ElKalak2016, Gupta2018,Ciampi2021}, 
being listed or private~\cite{Gupta2018b}, and age~\cite{Altman2010} influence both what 
the model learns and its accuracy.
As a practical example, several studies highlight that smaller firms are riskier;
one possible reason is that they have fewer clients~\cite{Back2005}, and are therefore
more exposed to losing one or more of them.

Therefore, to avoid confusion, it is necessary to clearly
identify the sample of firms included in the study, specifying the economic
sector, the size, and other characteristics used for the selection (who); 
the country used for the study (where);
data years (when); the features, the model, the metrics, and the validation
procedure used (how); and the type of financial distress (e.g., bankruptcy or default) being forecast 
and its horizon (generally one to three years) (what).



Differently from most studies, which focus on listed firms~\cite{Altman1968, Barboza2017} or on
SMEs (small and medium enterprises)~\cite{Edmister1972,Ciampi2018},
our study targets the whole set of
firms that file financial statements (in practice, Italian
limited-liability companies, which are required to deposit their
annual accounts with the Business Register) in Italy from 2010 to
2025, including
in the analysis accounting, credit, and other sources of information.
We predict both bankruptcy and default using the previous year's
firm data (one-year forecast horizon).
Our study includes two granular credit datasets; one of them, Anacredit,
a European regulated dataset, has, to the best of our knowledge, never been
used for similar analyses.

With more than 250 features, about 5.3M firm-years, and $450{,}000$ Italian companies of
multiple sizes, our study addresses a common limitation of previous studies
in terms of both feature set and sample size~\cite{Ciampi2021, Cheraghali2023,Kuizinien2022};
for reference, the median number of predictors in the literature is 13 and the
median sample size is around 5,000~\cite{Cheraghali2023}.

Restricting the analysis to a subset of firms was probably needed in the
early studies because only traditional models were available; such models
are able to capture only linear
relationships between independent and dependent variables.
Today, larger datasets and more complex models allow us to include all the
firms instead of splitting the data into smaller subgroups, letting the models
learn common patterns and differentiate between subgroup characteristics.
We compare traditional approaches,
machine learning models~\cite{CatBoost, Goulin2017, Chen2016},
more advanced neural-network approaches~\cite{gorishniy2025, holzmuller2024better},
AutoML approaches~\cite{agtabular, wang2021},
and recently introduced tabular foundation models~\cite{Hollmann2023, qu2025}.

By examining different distress events within the same dataset, our work
identifies both common determinants and event-specific
patterns, providing evidence that bankruptcy and default are
related but distinct phenomena. 
Our study emphasizes the importance of
combining heterogeneous information to capture the complex economic
mechanisms underlying firm distress. To better understand the results,
we apply explainable AI techniques to identify which features are
important for each prediction task.


\medskip

\noindent
\textbf{Contributions.} 

The main contributions of this work can be summarized as follows: 
\begin{enumerate}[noitemsep,topsep=0pt]
    \item We build a large-scale dataset of about $450{,}000$ Italian companies that
    filed balance sheets, integrating balance-sheet data, credit data 
    , and firm attributes, with more than 250 features.
    \item We study adjusted default and bankruptcy prediction on the same firms,
    and we compare them in terms of the data required and
    machine-learning approaches for better performance.
    \item We show that balance-sheet data are crucial for
    bankruptcy prediction, whereas credit data are better suited for
    default prediction; the combination of both datasets improves
    both prediction tasks.
    \item We benchmark traditional approaches, machine learning models, neural
    networks, AutoML approaches, and tabular foundation models.
    \item We investigate the importance of credit data
    and balance-sheet features in explaining firms' 
    financial distress, using explainable artificial 
    intelligence (XAI) techniques to interpret model predictions.
\end{enumerate}
\medskip

\noindent
\textbf{Roadmap.} 
In Section~\ref{sec:related} we present the most relevant works for our research.
In Section~\ref{sec:data}, we present the datasets.
Section~\ref{sec:methodology} explains the methodologies that we applied
to train and test models and how we conduct the experiments. In
Section~\ref{sec:experiments} we present our
results. Finally, in Section~\ref{sec:conclusion}
we draw conclusions, outline possible future work, and 
highlight the limitations of this study.

\section{Related Work}
\label{sec:related}

In the financial sector, data are usually available in tabular format (i.e., as a table). 
For example, each row of balance-sheet datasets typically represents a specific company
in a given year, with features (columns) such as revenues and assets.
Similarly, credit records detail the status of individual loans (such as granted amounts). Whereas this format dominates the 
industry because of the widespread use of relational databases, it
presents unique challenges for prediction tasks.

There is an extensive body of literature on financial distress prediction that starts from tabular data.
In recent years, several literature reviews have been conducted~\cite{Alaka2018, Kim2020, Dasilas2024,Shi2019} 
, with some 
focusing on SMEs~\cite{Ciampi2021, Cheraghali2023}.
Bankruptcy prediction has been the predominant focus, with the majority of 
studies concentrating on the 
non-banking sector~\cite{Dasilas2024}.
Bankruptcy and default prediction are distinct tasks, but the literature
addresses them with the same methodological approach (similar preprocessing,
models, and evaluation protocols); we therefore discuss them together.
However, despite these similarities, they differ in some aspects.
For instance, defaults occur more frequently than bankruptcies: in our dataset
(Section~\ref{sec:data}), roughly 23\% of the firms defaulted at least once
during 2010--2024, compared with roughly 9\% that went bankrupt.




We characterize prior 
studies according to their major contributions.
We first review the preprocessing techniques, models, evaluation
metrics, and evaluation procedures commonly used in related work.
We then discuss the data sources that are the main focus of this study:
starting from \emph{financial ratios}, because they characterize the early stages
of this research field, then we cover alternative data sources.
Subsequently, we introduce previous studies that compare different 
financial distress definitions.
We conclude 
by positioning our analysis with respect to prior studies.

\subsection{Preprocessing}

Preprocessing data before inputting them into a predictive model is a well-established
approach for enhancing model performance. However, preprocessing is often overlooked
or not adequately considered~\cite{Kuizinien2022}. It encompasses a range of techniques,
including outlier capping or removal, feature scaling, missing data imputation, and handling class
imbalance---each of which is commonly employed in bankruptcy and default
prediction, where the quality of data is often problematic. 


Among the preprocessing techniques, most studies focus on \textbf{balancing techniques}.
Random under-sampling (RUS)~\cite{Zelenkov2021} and
synthetic minority over-sampling techniques (SMOTE)~\cite{Zelenkov2021, Fasano2024} are
widely adopted, alongside other oversampling methods~\cite{Zelenkov2021, Shen2020}.
The predominant strategy in the literature involves using RUS to achieve a fully balanced 
dataset~\cite{Barboza2017, Moscatelli2020, duJardin2022}. 

A further crucial aspect of preprocessing tabular data is the \textbf{treatment of 
missing values}.
Several 
imputation methods have been developed to address missing data, ranging from simple 
approaches such as mean, median, or mode imputation to more
sophisticated techniques such as 
multiple imputation and k-nearest neighbors (KNN). 
\citet{Shumway2001} was among the first to propose
forward fill (FF), a technique that imputes missing
values using the corresponding feature from the previous year. Although many studies simply drop the
rows that contain any missing values, this approach may not be optimal, as
eliminating incomplete observations can disproportionately remove firms with specific
characteristics, thereby introducing selection bias and reducing the representativeness 
of the sample~\cite{Zmijewski1984,Balcaen2006}, especially when SMEs are included in 
the analysis. 
\citet{Zmijewski1984} highlighted two different biases that affect most of the studies that 
deal with financial distress prediction: (1) selecting nonrandom samples and (2) using 
complete data (including only samples with no missing values).
In this study we correct both biases by including all the firms in the sample. We are able
to do that thanks to the increase in data availability and the development of complex
models.
For a more detailed discussion we refer to Appendix~\ref{app:imputing}.

Another common approach is to include feature selection in the preprocessing pipeline~\cite{duJardin2009,Cheraghali2023}.
This procedure is needed for traditional models, but it is less critical for 
modern tree-based algorithms because they are able to automatically identify the most
important features. 
We do not include feature selection, because we 
believe that the appropriate way to model 
bankruptcy is to include a broad set of predictors, following \citet{Jones2017}.


\subsection{Modeling Approaches}
Over the years, various methodologies have been employed to address the
problems of default and bankruptcy prediction, 
beginning with statistical approaches~\cite{Altman1968}. In recent
decades, there has been a clear shift toward machine-learning
models. Despite differences in the time periods covered and specific focal points, existing
surveys consistently identify the most commonly applied models,
including statistical approaches such as MDA~\cite{Barboza2017} and
logistic regression (LR)~\cite{Ohlson1980, Barboza2017}, and machine-learning
algorithms such as support vector machines (SVM)~\cite{Kim2011, Barboza2017},
neural networks~(NN)~\cite{Wilson1994, Barboza2017}, decision trees (DT)~\cite{Barboza2017}, 
random forests (RF)~\cite{Barboza2017}, and 
boosting algorithms~\cite{Barboza2017}. 


The majority of studies 
agree that machine-learning models outperform traditional
statistical approaches~\cite{Barboza2017, Kim2020}. However, the optimal methodology for addressing this problem
remains an open question, as empirical findings are often
contradictory~\cite{Balcaen2006,clement2020machine}, probably because model 
performance depends heavily on dataset characteristics, including sample size and 
firm heterogeneity.


Furthermore, there is a growing trend toward hybrid modeling approaches, which 
integrate multiple machine-learning techniques to enhance predictive
performance~\cite{Kim2016, Dasilas2024}. More recently, deep learning
methods have gained prominence,
with recurrent neural networks (RNN)~\cite{Kim2021}, convolutional neural 
networks (CNN)~\cite{Hosaka2019, duJardin2022}, and graph neural
networks (GNN)~\cite{Zandi2024} being increasingly explored. 
Of particular interest are approaches that 
incorporate CNNs, which require the transformation of financial ratios into gray-scale 
images. Although fundamentally different from other techniques, they
have demonstrated promising results~\cite{Hosaka2019, duJardin2022}.

\subsection{Evaluation Metrics}
\label{sec:related-metrics}

Metrics provide an overview of model performance and are essential for comparing 
different approaches. The choice of evaluation metrics should be made
with careful consideration of the problem characteristics. Different metrics capture
different aspects of model performance~\cite{Balcaen2006}:
some metrics 
assess discriminatory power (e.g., ROC-AUC), others evaluate 
the quality of predicted probabilities (e.g., Brier Score), 
and still others measure classification correctness (e.g., F1-score)~\cite{Lessmann2015}.

The primary evaluation metrics reported in the literature include the Receiver Operating
Characteristic Area Under the Curve (ROC-AUC), 
F1-score, and Type
I and II errors~\cite{Kuizinien2022, Dasilas2024}. 
Despite recent efforts to incorporate multiple evaluation metrics, 
a substantial proportion of studies (30.89\%) still rely on a single 
performance metric~\cite{Kuizinien2022}. 


We employ a diverse 
set of metrics: ROC-AUC, MCC (see below), Area Under the Precision-Recall Curve
(PR-AUC),
and F1-score. ROC-AUC 
and F1-score allow us to compare our approach with previous 
studies, with the former providing insights into 
discriminatory power and the latter into classification 
capability. 
We include PR-AUC---a metric rarely used in this 
specific task---because ROC-AUC can be overly optimistic
on highly imbalanced datasets where the majority of negative samples 
are easily assigned low scores~\cite{Flach2015, Imani2026, Richardson2024}. 
Instead, MCC provides a clear comparison of label correctness against a 
random classifier.

\subsection{Evaluation Procedure}
Metrics for each machine learning model are often calculated on out-of-sample data,
beginning with 
standard training--testing splits and extending to more complex cross-validation 
strategies, which involve training the model multiple times on different subsets of 
the dataset. Given that the objective of the algorithm is to forecast financial 
distress in the future, employing an out-of-time sample approach may offer a more 
reliable evaluation of model performance~\cite{Dasilas2024, Chakraborty2017}. 
Consequently, an increasing number of works 
have begun incorporating time-aware evaluation~\cite{Barboza2017,
Kim2021, Lombardo2022, duJardin2022}. 

Furthermore, training and testing the model on 
the same period might lead to an overly optimistic evaluation of the
model: the model may learn features that are important for a
particular year but may not be useful in future ones.
Accordingly, we include temporal considerations in the
validation and testing phases to ensure a robust and reliable evaluation of model 
performance.

\subsection{Financial Ratios}
\label{sec:related-financial-ratios}

As mentioned in the Introduction, 
financial ratios are ratios between two features taken from
the company’s balance sheet or from the stock market and are often strong
predictors of bankruptcy. We therefore use them as input features in
our models.

\citet{Beaver1966} pioneered the use of financial ratios for 
corporate failure prediction, within a univariate analysis framework. 
Later, \citet{Altman1968} used multivariate analysis 
and developed the well-known Z-score model. The original Z-score 
combines five financial ratios, most of which are included in this study, and 
weights them according to coefficients derived through multiple 
discriminant analysis (MDA). Subsequent research confirmed the 
predictive ability of the model and established its relevance in 
bankruptcy prediction~\cite{Altman2005}.

Researchers later proposed extensions of the Z-score 
by modifying both the variables and the coefficients to capture 
the characteristics of private (unlisted) firms~\cite{Altman2005}. In 
addition, \citet{Altman2005} discussed a revised version of the model 
that target 
non-manufacturing firms and companies operating in emerging markets.
\citet{Altman2017} tested the $Z''$-score model on a large dataset
covering many countries, and also reported results for Italy.

Early literature focused on statistical methodologies, where 
calculating financial ratios---rather than inputting raw accounting 
information directly into the model---was an almost essential preprocessing step. 
Furthermore, using financial ratios as features allowed researchers 
to embed domain knowledge into the models. Recently, with the advent 
of big data and modern machine-learning algorithms, this paradigm has 
started to shift. Modern algorithms (e.g., gradient boosting decision trees) 
can handle raw balance-sheet data effectively. Simultaneously, the 
continuous increase in dataset sizes allows these models to learn 
complex patterns directly from the raw data. 

\subsection{SMEs' Financial Ratios Quality}
The use of financial ratios for SMEs faces difficulties because of the quality~\cite{Pompe2005b, Ciampi2021} and availability~\cite{Back2005} 
of these firms' financial data. 
First, smaller firms
in Italy, as in most countries, may file a reduced balance
sheet~\cite{Altman2010,Ciampi2018} or they are not obliged
to publish it~\cite{Back2005,Altman2010}. Even when available, their
financial data are less reliable 
for several reasons~\cite{Beaver2012,Ciampi2018, daSilvaMattos2024}.
They are not subject to external or internal audit, unlike 
larger firms~\cite{daSilvaMattos2024}.
\citet{Beaver2012,daSilvaMattos2024} document a propensity 
to alter the balance sheet, by exploiting ambiguous definitions
or by deliberately misreporting, so that the firm appears healthier.
Finally, financial ratios are less effective~\cite{Ciampi2018}
and less mathematically stable~\cite{Ciampi2021} for smaller firms,
because these firms report lower figures.

\subsection{Beyond Financial Ratios}
Developing pipelines that rely exclusively on balance-sheet data and financial 
ratios presents inherent limitations~\cite{Balcaen2006}. Traditional accounting measures of 
performance record only the history of a firm. Adopting a broader 
perspective, inspired by multi-dimensional performance frameworks, suggests 
that an optimal dataset should include a combination of financial measures, 
which record the results of actions previously taken, and operational measures that 
are drivers of future performance~\cite{ARGENTI1976, MALTZ2003}. Integrating these extra-financial 
dimensions into data sampling and feature engineering allows early warning signals 
to be detected well before they materialize in cash flows~\cite{MALTZ2003}.
Despite this, most research 
on bankruptcy or default prediction
focuses on financial ratios (see the surveys by 
\citet{Dasilas2024} and \citet{Kuizinien2022})
and on balance-sheet data~\cite{Lombardo2022, duJardin2022, Moscatelli2020}.

Recently, some studies have explored other types of data; for
instance, tax information~\cite{Lukason2019}, website indicators~\cite{Crosato2024}, 
textual disclosures~\cite{Mai2019}, soft information~\cite{Lehmann2003},
and transactional data~\cite{Kou2021},
among others~\cite{Dasilas2024, Kuizinien2022, MuozIzquierdo2019,duJardin2016}. 
Only a small number of studies compare results obtained with and without these
additional data sources~\cite{Back2005,Liang2016}. Among these works,
\citet{Liang2016} compared the importance of corporate governance indicators (CGIs) and financial ratios for predictive 
accuracy.
In contrast, \citet{daSilvaMattos2024} observed that financial ratios have limited
importance for bankruptcy prediction when other data sources are
included.

When additional data sources are included, the types of companies
in the analysis must be considered, 
because the data available for 
public, private, and smaller firms differ sharply. For example, studies of public
firms that rely on market information are simply not applicable to private
companies.
Without market information, studies of SMEs 
rely mainly on CGIs, credit information, and firm attributes (e.g., economic sector and age).

\citet{Altman2017} studied the effect of firm characteristics on bankruptcy 
prediction. 
The authors examined whether the inclusion of firm size, economic sector,
and firm age improves model accuracy. Despite a generally positive effect, 
their results were mostly not statistically significant. 
In our results, including these features has a larger effect on model accuracy, 
likely because we employ more complex models capable of better capturing underlying 
data patterns.

Several studies examine how credit information (payment behavior) affects
model performance.
\citet{Altman2010} include two credit classifications in an 
extended feature set, together with other independent 
variables. They showed that the extended feature set improves 
model outcomes, especially when limited
balance-sheet data are available~\cite{Back2005,Ciampi2018}.
\citet{Back2005,Ciampi2018,Altman2022} reported that payment behavior,
when combined with financial ratios, improves model accuracy. 
In particular, \citet{Back2005} compared bankruptcy and payment
delays.
However, the gains reported in previous studies are much smaller than
ours.
The only previous study that uses more detailed credit data, although still not comparable
to ours, is
\citet{Moscatelli2020}, who used credit register
data (see Section~\ref{sec:data}) to examine credit risk among Italian
non-financial companies. 
Their main finding is that
machine-learning methods can improve prediction, especially when large
datasets are available. 

Many previous studies conduct analyses similar to ours. Beyond more
detailed credit information, a larger sample, and more advanced models, 
one of our main contributions is to use the same dataset
with two distress definitions: bankruptcy and default. Our
study addresses the question of which data are more useful for 
each distress definition. We observe substantially larger 
differences between bankruptcy and default.

\subsection{Financial Distress Definitions}
As we mentioned earlier,
predicting different definitions of financial distress is important~\cite{Gupta2018}:
different stakeholders may be interested in one definition or another. 
The most common definition is bankruptcy, but predicting other definitions 
is useful when the aim is to capture early-warning signals. 
Despite this, most studies do not study default,
relying only on thresholds applied to accounting data~\cite{Lin2012,Gupta2018,Gupta2018b}.
This may reflect the difficulty of obtaining default information~\cite{Lin2012}.


The results of different works on prediction of financial
distress often arrive at different
conclusions. \Citet{Gupta2018} found a significant 
difference in the estimated model parameters. \citet{Hayden2003}, instead, found that
a model trained for bankruptcy prediction can be used to predict default,
and vice versa. 
Our results, although methodologically closer 
to those of \citet{Hayden2003}, corroborate the findings of \citet{Gupta2018}.
The conclusions of \citet{Hayden2003} may reflect the low performance of the models used:
a poorly performing model remains poorly performing when the prediction task changes.
A subsequent study by \citet{Lin2012}, which reports higher performance, found that each model
performs better when evaluated on the distress definition it was trained on.

\citet{Grice2001} used a Z-score model to test how performance changes when 
a model trained only on bankruptcies is applied to a broader default definition, and vice versa.
In both cases there is a difference in performance, although it is not statistically significant.
Our work trains the models on disjoint sets of tasks, rather than on their union, and provides a more detailed investigation,
using more complex models and a richer set of data, so that the comparison is clearer.

\subsection{Positioning with Respect to Prior Work}

The studies discussed in the previous section differ along many dimensions. 
To position our work, Table~\ref{tab:related_work_data} summarizes their 
data characteristics, which are the main focus of this paper, 
although models and preprocessing pipelines also vary considerably. 
No prior study matches ours in terms of scope, data richness, and firm coverage.
Indeed, many studies restrict their analysis to specific subsets of firms 
(e.g., SMEs or listed companies) or rely on a limited set of predictors.

Looking at the prediction targets in Table~\ref{tab:related_work_data},
the first aspect that stands 
out is the prevalence of bankruptcy prediction models. 
\citet{Back2005} is the only study to consider both bankruptcy and default 
prediction; however, rather than modeling them separately, they combine them 
into a single multiclass classification problem.



\begin{table}[htb]
    \centering
    \footnotesize
    \caption{Comparison of related studies using financial and complementary
    data for predicting corporate bankruptcy or default. \emph{R}, \emph{B},
    \emph{C}, and \emph{Att.} denote financial ratios, balance-sheet data,
    credit data, and firm attributes, respectively; \emph{Oth.} groups
    non-accounting sources 
    \emph{Bankr.}, \emph{Def.}, and \emph{Both}
    abbreviate bankruptcy, default, and the two tasks jointly.
    \emph{\#Feat.} counts the predictors in the richest estimated
    specification. \emph{N} is the number of firm-year observations when
    the study is a panel and the number of firms when it is a
    cross-section. ``--'' marks information not available.}
    \label{tab:related_work_data}
    \resizebox{\textwidth}{!}{%
        \begin{tabular}{l l c l c l r c}
            \toprule
            Authors & Ctry & Task & Data & \#Feat. & Type & $N$ & Years \\
            \midrule
            \citeauthor{Back2005} ('05) & FIN & Both & R + C + Att. & $\sim$20 & -- & 3{,}199 & 1996 \\
            \citeauthor{Altman2010} ('10) & UK & Bankr. & R + Att. & $\sim$20 & SME & 5.8M & 2000--2007 \\
            \citeauthor{Liang2016} ('16) & TW & Bankr. & R + CGI & 190 & Listed & 478 & 1999--2009 \\
            \citeauthor{Altman2017} ('17) & 34 ctry & Bankr. & R + Att. & 4/9 & Non-fin. & 8M & 2007--2010 \\
            \citeauthor{Barboza2017} ('17) & US & Bankr. & R & 11 & Listed & $\sim$15
            {,}000 & 1985--2013 \\
            \citeauthor{Ciampi2018} ('18) & IT & Bankr. & R + C + Att.& $\sim$20 & Small & 2{,}000 & 2008--2016 \\
            \citeauthor{Hosaka2019} ('19) & JP & Bankr. & R + M & 245 & Listed & 2{,}164$^{a}$ & 2002--2016 \\
            \citeauthor{Lukason2019} ('19) & EE & Bankr. & R + Tax & 14 & SME & $\sim$21{,}000 & 2011--2017 \\
            \citeauthor{Mai2019} ('19) & US & Bankr. & R + M + Oth. & 36+txt$^{b}$ & Listed & 94{,}994 & 1994--2014 \\
            \citeauthor{Moscatelli2020} ('20) & IT & Def. & B + R + C + Att. & 26$^{c}$ & Non-fin. & 250k & 2011--2017 \\
            \citeauthor{Kim2021} ('21) & US & Bankr. & R + M & 8 & Listed & 454{,}752 & 2007--2019 \\
            \citeauthor{Kou2021} ('21) & CN & Bankr. & Oth. & $\sim$80 & SME & 170k & 2016--2018 \\
            \citeauthor{Altman2022} ('22) & HR & Def. & R + C + CGI & 164$^{d}$ & SME & 2{,}040 & 2015--2019 \\
            \citeauthor{duJardin2022} ('22) & FR & Bankr. & R & 60 & -- & $\sim$600{,}000 & 2005--2016 \\
            \citeauthor{Lombardo2022} ('22) & US & Bankr. & B & 18 & Listed & 78{,}682 & 1999--2018 \\
            \citeauthor{Crosato2024} ('24) & IT & Bankr. & B + Oth. & 27+ & SME & 152{,}559 & 2018 \\
            \hline
            Ours & IT & Both & B + R + C + Att. & up to 260 & Non-fin. & 5.3M & 2010--2024 \\
            \bottomrule
        \end{tabular}%
    }
    \vspace{0.4em}
    {\raggedright\footnotesize
    $^{a}$~Firms (102 bankrupt and 2{,}062 continuing), not the 7{,}520
    training images, which include synthetic observations.
    $^{b}$~Numerical predictors only; textual disclosures are an additional
    input and are not included in this count.
    $^{c}$~Retained for estimation, out of 38 candidates.
    $^{d}$~Passed to the LASSO. The Omega Score uses the 11 variables
    retained for the 60-day default definition.\par}
\end{table}


Our dataset offers the widest set of features among existing studies and ranks 
among the largest in terms of sample size. Crucially, it is the only one 
combining both high dimensionality and a large number of observations—a dual
requirement for enabling advanced models to capture complex patterns. A 
limited feature set restricts the breadth of available information, whereas
a small sample size prevents the model from learning complex relationships 
without the risk of overfitting. Furthermore, ours is the only dataset to 
integrate balance sheet data, financial ratios, firm attributes, and granular 
credit information sourced from two distinct credit registers, including 
multiple features from each source. This is particularly valuable because 
combining multiple data sources at this scale remains rare in the 
literature~\cite{Shi2019}.

For example, relative to \citet{Altman2017}, our dataset contains a 
comparable number of records but includes substantially more features. 
Conversely, compared to \citet{Hosaka2019}, we include roughly the 
same number of features while covering an order of magnitude more 
firm-years. Another closely related study is \citet{Moscatelli2020}; 
however, our sample spans a longer time horizon, resulting in a 
higher number of firm-year observations.

\section{Data and Preprocessing}
\label{sec:data}

In bankruptcy and default prediction, accounting variables and payment 
behavior are
commonly used. The first consists of balance-sheet information, which
is publicly available only for listed companies through annual financial
reports, typically published in unstructured formats such as PDFs,
making them difficult to use.
The second is represented by credit
data, which are private (typically available to banks) and
provide direct information on firms’ creditworthiness. 
Most studies in the literature rely on either balance-sheet or
credit data in isolation.

In our study,
we leverage the two data sources augmented with firm-level 
information.
Furthermore, we employ accounting information in two formats:
financial ratios and raw balance-sheet data.
Our dataset is larger than those typically 
employed in prior studies, encompassing up to fifteen years 
of observations across around 450,000 firms. This yields a total of 
5.3 million firm-year records, which include 41,521 bankruptcies and 
101,125 defaults. 
For more details, refer to Appendix~\ref{app:data}.

\subsection{Data Sources}
\label{subsec:dataset-data-sources}

Now we proceed to describe the two main categories of our data:
balance sheet and credit information, as well as some additional
attributes for each company.

\subsubsection{Accounting Variables}
\label{subsubsec:dataset-balance}

Balance-sheet 
are typically accessible in an unstructured format
and only for publicly listed companies. 
The Bank of Italy, on the other hand, has a comprehensive database
containing the structured financial statements of 
most medium- and large-sized firms that might be unlisted.

\paragraph{Raw Balance-sheet Dataset}

\ 

In our study, 
we use these data for the period 
spanning 2010 to 2024, referring to it as \DatasetBalanceSheet. 
The features within this dataset consist 
of raw accounting values directly reported by the firms.
A complete list of these variables is provided 
in Table~\ref{tab:balance_features}.


\paragraph{Financial Ratios Dataset}

\ 

We use the raw balance-sheet data to additionally compute a set of \emph{financial ratios} 
following \citet{Altman1968} and later adaptations by 
\citet{Barboza2017}. Because these ratios are specifically tailored to detect 
corporate financial distress, we incorporate them to leverage their well-documented 
predictive power \cite{Altman1968, Altman2005, Altman2017, Barboza2017}. A comprehensive
description of these variables is provided in Table~\ref{tab:financial_indicators}. 
Throughout this paper, we refer to this collection of features as \DatasetFinancialRatios.


\subsubsection{Credit Data}
\label{sec:dataset-credit}

The second type of information that we use is formed by companies' credit history,
including values such as interest rate for a given loan or days past
due. We have two sources of credit information: the central credit
register (CR) and the AnaCredit databases.

Given the high granularity of the original datasets, which contain
monthly loan-level information, we performed a two-level aggregation to align the data 
with our yearly firm-level study. First, we aggregated the loan-level records to 
the firm level; subsequently, we rolled up the monthly data into yearly 
observations. The aggregation varied by variable type: monetary amounts 
were averaged, whereas categorical variables were aggregated using the mode. 
For risk indicators, we computed the mean during the initial loan-to-firm 
aggregation, followed by extracting both the maximum and the most recent values 
during the temporal aggregation from quarters to years.

Some firms do not hold active loans, or their loan amounts fall below the 
mandatory reporting threshold of the credit datasets. These may be
firms that have not requested loans or firms to which a loan was not
granted. Consequently, these firms have accounting records from
\DatasetBalanceSheet, but they do not have entries in the credit datasets.
To reduce the bias in the data, we insert those companies in the two
credit datasets by setting amount values such as \emph{grantedAmount} 
equal to zero and leaving empty other entries,
such as \emph{purposeOfLoan} or \emph{typeOfGuarantee}.

\paragraph{The Central Credit Register Dataset}

\ 

The first dataset (we refer to it as \DatasetCredit) is a very large and highly granular dataset 
of credit information about all the Italian
companies belonging to the Italian central credit register. The central credit register is an
information system on the debt of the customers of the banks 
and financial companies, supervised by the
Bank of Italy. It collects information on customers’ borrowings
from the banks and 
provides them
the risk position of each customer.
The banks report on a monthly basis to the Bank of Italy 
the total amount of credit due from their
customers: information about loans of at least 30,000 
euros and nonperforming loans of any amount.

More details on the features are shown in
Table~\ref{tab:credit_features}. We can mention in particular: 
margins (i.e., granted amount minus used amount), which
can show signs of difficulty for the firm, and overdraft 
and past due, which indicate certain difficulty in
debt repayments. 

\paragraph{The AnaCredit Dataset}

%

\ 

The second dataset, AnaCredit (Analytical Credit Datasets), is a
granular loan-level database covering bank lending across the euro area.
Available since September 2018, it provides harmonized, mostly monthly
updated information on credit extended to firms and other legal
entities, including borrower characteristics, loan terms, collateral,
and credit risk indicators. Developed by the European
Central Bank in response to
information gaps exposed by the global financial crisis of~2008, AnaCredit
offers a comprehensive view of both European banks’ credit exposures
and borrowers’ overall indebtedness across lenders, supporting
analyses of credit risk, financial stability, and monetary policy
transmission.



From the AnaCredit dataset we selected (out of about 90 features) 
the subset of features that are more closely related to the companies’
behavior towards the banking system. We refer to this dataset as
\DatasetAnaCredit. More details can be found in Table~\ref{tab:credit_features}.


\DatasetAnaCredit contains a feature called \pd,
which represents an estimate of the probability that the company will
enter default within a year. For each row of the dataset, this value is
produced by the bank to which the row refers. Details about how this
value is calculated depend on the corresponding bank that calculates it
and are not public. 

\subsubsection{Company Attributes}
\label{sec:data-attributes}

Finally, we include the following five attributes for each
company: company's economic activity codes (Italian and
European), geographic area, company size, and years in business.
We refer to these features as the \DatasetAttributes
dataset. More details can be found in Appendix~\ref{app:attributes}.

\subsection{Training and Testing}

\begin{figure}
    \centering
    \includegraphics[width=1\linewidth]{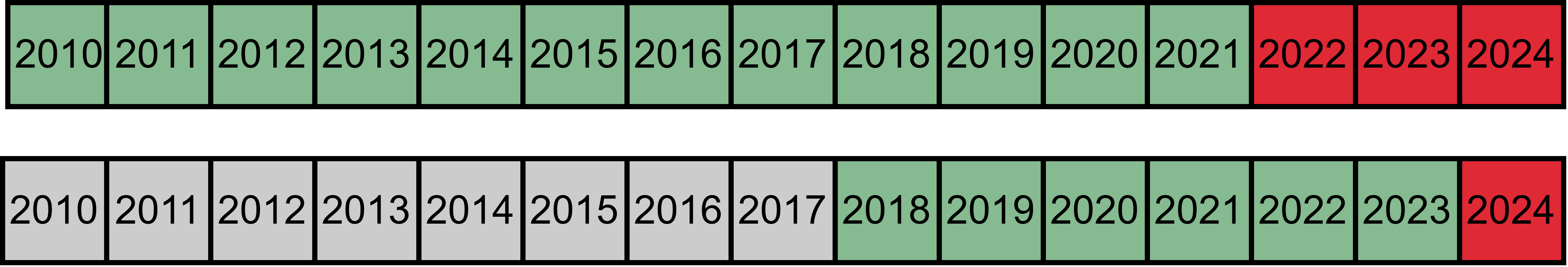}
    \caption{
     The diagram uses color-coding to illustrate the years included in the 
     training and test splits used in our experiments. 
     Green cells denote years included in the 
     training set, red cells indicate years included in the test set, 
     and grey cells mark discarded periods.
    }
    \label{fig:train_test}
\end{figure}

Following~\citet{Barboza2017}, we partition the data by year for training and
testing. 
Note that when we build a model, we test it on future years that don't
overlap with those of the training set. 
This, although it makes the
prediction task harder, ensures that the model does not learn
information about individual years, making it applicable for the
future, as real scenarios require.

Figure~\ref{fig:train_test} illustrates the two train-test splits evaluated 
in our study. The first split encompasses a larger timeframe (2010\footnote{Our 
dataset contains data from
2009. However some financial ratios require data from the previous year,
so the first year in which we have the full feature set is 2010.}-2021
for training and 2022-2024 for testing)  but cannot 
be used in experiments involving \DatasetAnaCredit, as this dataset 
is only available from 2018 onwards.
Consequently, the second split is 
specifically designed to accommodate \DatasetAnaCredit: 2018-2023
for training and 2024 for testing. To ensure a 
fair comparison across models, aligning the train and evaluation timeframes is 
essential. Furthermore, we found that excluding older data can actually
improve predictive performance. For these reasons, all reported results 
are based on the second split. Further details regarding this 
temporal comparison can be found in Appendix~\ref{app:data_years}.



\subsection{Preprocessing}
\label{sec:preprocessing}

In addition to the aforementioned preprocessing steps, for the credit-related 
datasets we performed feature engineering by expressing financial amounts 
as percentages of the total credit granted to each firm and appending these 
ratios to the existing feature set. Because the collected data suffer from 
substantial missingness, listwise deletion could introduce selection bias. 
Therefore, after evaluating several data imputation strategies, we adopted 
median imputation combined with missing-value indicators (see Appendix~\ref{app:imputing} 
for further details). Furthermore, 
unlike most prior studies that rely on approximately balanced 
samples~\cite{Barboza2017, Moscatelli2020}, we preserved a more realistic 
class distribution by applying RUS to achieve a 10:1 ratio of healthy 
to distressed firms.

\section{Methodology}
\label{sec:methodology}

We now describe the statistical and machine-learning models that we use
to investigate the effect of the various datasets on the two prediction
problems, as well as the study (through explainable AI techniques) of
the importance of the various input features on them.
%
%
%
%
%
%
%

To ensure statistical robustness, we repeat all experiments
using \emph{five independent random seeds}. 
Each run involves a complete retraining of the model, 
including the resampling, fitting, and evaluation procedures. 
The results in Section~\ref{sec:experiments} correspond
to the \textit{mean} and \textit{standard deviation}. 

\subsection{Evaluation Metrics}

We evaluate our models using the standard evaluation metrics used in
the machine-learning and financial-risk literature.
In addition, we use the 
\textit{Matthews correlation coefficient} (MCC)~\cite{Chicco2020}, which is a correlation-based measure 
that considers all four elements of the confusion 
matrix (true/false positives/negatives). 
It ranges from $-1$ (total disagreement) to $+1$ 
(perfect prediction), with $0$ indicating random 
performance. 
Unlike accuracy, MCC remains robust 
to severe class imbalance:

\begin{equation}
\label{eq:mcc}
\mathrm{MCC} = 
\frac{\mathrm{TP} \cdot \mathrm{TN} - \mathrm{FP} \cdot \mathrm{FN}}
{\sqrt{ (\mathrm{TP} + \mathrm{FP})(\mathrm{TP} + \mathrm{FN})(\mathrm{TN} + \mathrm{FP})(\mathrm{TN} + \mathrm{FN})}}
\end{equation}
 
In Eq.~\eqref{eq:mcc}, $\mathrm{TP}$, $\mathrm{TN}$, $\mathrm{FP}$, and
$\mathrm{FN}$ denote, respectively, 
the number of true positives, true negatives, false positives, and false negatives 
resulting from the binary classification task. 

Another metric that we include is PR-AUC: an evaluation metric 
for heavily imbalanced datasets. 
By summarizing the tradeoff between precision
(the accuracy of positive predictions) and recall (the ability to detect actual 
positive instances) across all possible decision thresholds, PR-AUC provides a 
single scalar value between 0 and~1. Unlike the ROC-AUC, which incorporates 
true negatives in its calculation,
PR-AUC focuses exclusively on the minority class.



\subsection{Models}
\label{sec:methodology-models}

We evaluate several models that are widely adopted in 
the financial distress prediction literature, including 
logistic regression (\textit{LR}),
multiple-discriminant analysis (\textit{MDA}),
random forests (\textit{RF}), and
neural networks~(\textit{NN}).
In addition, we include three gradient boosting algorithms 
known for their superior performance on tabular data: 
eXtreme Gradient Boosting (\textit{XGB})~\cite{Chen2016},
CatBoost~\cite{CatBoost}, and 
LightGBM (\textit{LGBM})~\cite{Goulin2017}. 


Recent studies in financial distress prediction have shown growing 
interest in newer ensemble methods and deep-learning architectures
\cite{Kuizinien2022, duJardin2022, Hosaka2019}.
We classify these models into three categories:

\begin{itemize}
    \item Automated Machine Learning (AutoML) Ensembles: These models automate the 
    training and stacking of several classifiers to optimize performance. In this work, 
    we use AutoGluon~\cite{agtabular} and FLAML~\cite{wang2021}. AutoGluon 
    tries to maximize predictive accuracy by stacking multiple models.
    Conversely, FLAML focuses on efficiency, employing a cost-minimizing optimization strategy to 
    rapidly find accurate models with minimal computational overhead.
    \item Deep Learning Architectures. We evaluate TabM~\cite{gorishniy2025} and RealMLP~\cite{holzmuller2024better}. 
    Unlike standard multi-layer perceptrons, TabM uses parameter-efficient routing to 
    create multiple independent subnetworks, effectively acting as an ensemble of 
    models trained jointly in a single forward pass. Conversely, RealMLP serves as a 
    highly optimized, robust MLP baseline, demonstrating that standard dense networks 
    can achieve highly competitive performance on tabular datasets when rigorously configured.
    \item Tabular Foundation Models. We test TabPFN~\cite{Hollmann2023} and 
    TabICL~\cite{qu2025}. TabPFN is a \emph{prior-data fitted network} that learns 
    to approximate Bayesian inference on tabular data; it is pre-trained entirely 
    on synthetic datasets and performs predictions in a single forward pass 
    without traditional training steps. TabICL expands on this by adapting the concept 
    of \emph{in-context learning} more directly to complex, mixed-type tabular structures.
\end{itemize}

The two tabular foundation models are specifically 
designed for small-scale datasets. To adapt them to our setting, we randomly subsample 50,000 
observations from the training split and perform inference 
on batches of 10,000 test instances at a time. 
During the subsampling process, we choose half of the context (i.e., the
training data that these models require) to be formed by a random set of
defaulted or bankrupt companies, and half of it by a random set of
healthy companies.
%



\subsection{Feature-Importance Analysis}
\label{sec:methodology-feature-importance}

In recent years, financial regulators have increasingly 
issued guidelines regarding the use of machine-learning models for
credit risk assessment and other financial applications. 
These recommendations emphasize not only predictive accuracy
but also the interpretability of models, as understanding the indicators 
of firm default is essential for practical applicability 
and regulatory compliance. Moreover, interpretability 
tools can provide some valuable insights into the causes of 
financial distress and offer decision-makers indications 
on how to prevent potential failures~\citep{Kim2020}.

Following the literature, we employ SHapley Additive 
exPlanations (SHAP)~\citep{Lundberg2017} to investigate 
the contribution of individual features to the model’s predictions
on the test set.
We use TreeExplainer~\citep{Lundberg2017} to have a fast and 
reliable explanation of the CatBoost model.

\section{Experimental Results}
\label{sec:experiments}

Now we present our main experimental findings.
We begin by discussing several key considerations that inform our
experimental approach; this section can be skipped in the first reading.
Next, we investigate how different data sources affect bankruptcy and default 
prediction. Subsequently, we benchmark recent machine learning models and then we apply an explainability approach to 
identify the key features driving the models' predictions. Finally, 
we compare our results against \pd, the standard probability of default used in practice.

\subsection{Experimental-Design Considerations}

We start by mentioning some considerations that underpin our
experiments.

We carry out the experiments using the best 
preprocessing configuration identified in our preliminary studies (see 
Appendix~\ref{app:preprocessing}). This 
preprocessing analysis
revealed two noteworthy phenomena that shaped 
our experimental design. First, firms approaching financial distress tend to 
exhibit a higher rate of missing values in their balance sheets (see Appendix~\ref{app:imputing}). 
Therefore, to reduce bias, we do not exclude firm-years that have
missing values. Second, the 
temporal split---specifically, the choice of training and testing years---significantly 
affects model performance (see Appendix~\ref{app:data_years}). Consequently, we conduct all 
the experiments using the same years for training and testing.

Furthermore, Appendix~\ref{app:hpo} details our application of hyperparameter 
optimization (HPO) to enhance model performance. However, these 
optimizations fail to yield improvements on the main test set. 
This outcome highlights the need for future research into time-aware 
cross-validation techniques \cite{Sheridan2013} for financial distress 
prediction. We hypothesize that this lack of improvement occurs 
because our training phase excludes the most recent data.

In Appendix~\ref{app:pds} we show that the 
\pd feature in \DatasetAnaCredit (introduced in Section~\ref{sec:dataset-credit}) 
improves the model's discriminatory
power, especially for default prediction. But when both
credit data sources are used this feature is less important.

\subsection{The Effect of Data Sources}
\label{data-sources}

As a first step, we analyze the effect of integrating multiple data sources 
(introduced in Section~\ref{subsec:dataset-data-sources}) on the model's 
performance. To systematically evaluate this,
we conduct experiments across various datasets and source combinations.
Table~\ref{tbl:exp:dataset-combinations} summarizes the dataset
combinations evaluated and outlines the 
abbreviations used throughout the remainder of the paper.
\begin{table}[htb]
\caption{Overview of dataset combinations and their included data
sources for the prediction tasks. Abbreviations: (B) Balance Sheet,
(R) Financial Ratios, (C) Credit, (A)
AnaCredit.\label{tbl:exp:dataset-combinations}}
\centering
\small 
\setlength{\tabcolsep}{8pt} 
\begin{tabular}{|c| c| c| c| c| c|}
\toprule
\textbf{Data Combination} & \textbf{Balance Sheet} & \textbf{Fin. Ratios} & \textbf{Credit} & \textbf{AnaCredit} & \textbf{Attributes} \\\midrule
\textbf{B} & \checkmark & & & & \\\hline
\textbf{R} & & \checkmark & & & \\\hline
\textbf{B+R} & \checkmark & \checkmark & & & \\\hline
\textbf{C} & & & \checkmark & & \\\hline
\textbf{A} & & & & \checkmark & \\\hline
\textbf{B+R+C} & \checkmark & \checkmark & \checkmark & & \\\hline
\textbf{B+R+A} & \checkmark & \checkmark & & \checkmark & \\\hline
\textbf{All (C)} & \checkmark & \checkmark & \checkmark & & \checkmark \\\hline
\textbf{All (A)} & \checkmark & \checkmark & & \checkmark & \checkmark \\\hline
\textbf{All} & \checkmark & \checkmark & \checkmark & \checkmark & \checkmark \\
\bottomrule
\end{tabular}
\end{table}


In Table~\ref{tab:catboost_results} we present the results for the
CatBoost model, which gave the best results overall,
even though similar trends hold for all models.
There are notable differences in the relative importance of the
available data sources across the two prediction tasks; yet, a common
characteristic is that for both of them
the best performance is achieved when all the data sources are
combined.

\begin{table}[htb]
\centering
\caption{F1, MCC, ROC-AUC, and PR-AUC scores of the CatBoost model trained on
different datasets for default and bankruptcy prediction. The
best-performing value for each metric is highlighted in bold with a
blue background, whereas values within one standard deviation of the
best result are shaded in grey.}
\label{tab:catboost_results}
\small
\setlength{\tabcolsep}{6pt}
\begin{adjustbox}{max width=\textwidth}
\begin{tabular}{c cccc | cccc}
\toprule
 & \multicolumn{4}{c}{\textbf{Bankruptcy}} & \multicolumn{4}{c}{\textbf{Default}} \\
\cmidrule(lr){2-5} \cmidrule(lr){6-9}
\textbf{Dataset} & \textbf{F1} & \textbf{MCC} & \textbf{ROC-AUC} & \textbf{PR-AUC} & \textbf{F1} & \textbf{MCC} & \textbf{ROC-AUC} & \textbf{PR-AUC} \\
\midrule
\textbf{B (2018)} & 21.75 $\pm$ 0.30 & 21.80 $\pm$ 0.38 & 90.55 $\pm$ 0.07 & 13.24 $\pm$ 0.16 & 29.32 $\pm$ 0.22 & 28.30 $\pm$ 0.21 & 89.32 $\pm$ 0.05 & 24.98 $\pm$ 0.17 \\
\textbf{R (2018)} & 20.63 $\pm$ 0.19 & 20.26 $\pm$ 0.24 & 88.85 $\pm$ 0.04 & 11.70 $\pm$ 0.23 & 22.33 $\pm$ 0.46 & 22.01 $\pm$ 0.45 & 85.35 $\pm$ 0.06 & 16.70 $\pm$ 0.10 \\
\textbf{B+R (2018)} & 22.04 $\pm$ 0.44 & 22.22 $\pm$ 0.54 & 90.61 $\pm$ 0.02 & 13.34 $\pm$ 0.25 & 29.53 $\pm$ 0.26 & 28.50 $\pm$ 0.26 & 89.44 $\pm$ 0.02 & 25.39 $\pm$ 0.10 \\
\hline
\textbf{C (2018)} & 11.71 $\pm$ 0.29 & 12.21 $\pm$ 0.29 & 78.74 $\pm$ 0.03 & 8.00 $\pm$ 0.08 & 30.86 $\pm$ 0.31 & 30.30 $\pm$ 0.34 & 88.68 $\pm$ 0.03 & 26.55 $\pm$ 0.28 \\
\hline
\textbf{A} & 15.74 $\pm$ 0.65 & 15.71 $\pm$ 0.62 & 81.49 $\pm$ 0.07 & 10.59 $\pm$ 0.47 & 30.61 $\pm$ 0.11 & 29.21 $\pm$ 0.10 & 89.32 $\pm$ 0.04 & 24.84 $\pm$ 0.19 \\
\hline
\textbf{B+R+C (2018)} & 22.43 $\pm$ 0.35 & 22.69 $\pm$ 0.45 & 91.03 $\pm$ 0.04 & 13.90 $\pm$ 0.20 & 40.20 $\pm$ 0.14 & 39.32 $\pm$ 0.15 & 94.17 $\pm$ 0.04 & 38.11 $\pm$ 0.36 \\
\hline
*\textbf{B+R+A} & 22.41 $\pm$ 0.17 & 22.62 $\pm$ 0.22 & 90.98 $\pm$ 0.05 & 14.10 $\pm$ 0.22 & 38.59 $\pm$ 0.38 & 37.87 $\pm$ 0.39 & 93.84 $\pm$ 0.04 & 36.37 $\pm$ 0.28 \\
\hline
\textbf{All (C) (2018)} & \good{26.21 $\pm$ 0.32} & \good{26.57 $\pm$ 0.28} & 91.75 $\pm$ 0.03 & 17.61 $\pm$ 0.34 & 40.92 $\pm$ 0.29 & 40.00 $\pm$ 0.30 & 94.21 $\pm$ 0.03 & 38.54 $\pm$ 0.20 \\
\hline
\textbf{All (A)} & \good{26.28 $\pm$ 0.15} & \good{26.68 $\pm$ 0.23} & 91.71 $\pm$ 0.03 & 17.68 $\pm$ 0.23 & 39.03 $\pm$ 0.22 & 38.25 $\pm$ 0.23 & 93.93 $\pm$ 0.06 & 36.70 $\pm$ 0.26 \\
\hline
*\textbf{All} & \bestb{26.29 $\pm$ 0.24} & \bestb{26.73 $\pm$ 0.30} & \bestb{91.81 $\pm$ 0.03} & \bestb{17.97 $\pm$ 0.08} & \bestb{41.46 $\pm$ 0.22} & \bestb{40.78 $\pm$ 0.22} & \bestb{94.68 $\pm$ 0.04} & \bestb{40.05 $\pm$ 0.12} \\
\bottomrule
\end{tabular}
\end{adjustbox}
\end{table}


\subsubsection{Bankruptcy Prediction}
\label{sec:experiments-bankruptcy-prediction}

For bankruptcy
prediction, balance-sheet information emerges as the most informative
individual source of data, outperforming both credit datasets when used
in isolation. 
This finding is interesting because it is not
obvious a priori that accounting information should dominate
credit-related variables. Furthermore, \DatasetBalanceSheet
also provides more information compared with \DatasetFinancialRatios,
which, recall from Section~\ref{sec:related-financial-ratios}, were
specifically designed to predict corporate bankruptcy.

Historically, financial ratios were essential for normalizing input features 
and explicitly injecting domain knowledge---a practice that remains
particularly important when working with small datasets and statistical models~\cite{Balcaen2006}. 
However, modern machine-learning models 
trained on large-scale datasets, such as ours, can natively handle diverse
feature scales and learn complex patterns directly from raw data.
Nevertheless, a notable advantage of \DatasetFinancialRatios lies in their 
feature efficiency: they can include a substantial 
amount of predictive information using significantly fewer 
features compared to the raw \DatasetBalanceSheet.
In an unreported experiment, we provide the model with all (and only)
the features used to derive financial ratios. The model was unable to
achieve the same performance as \DatasetFinancialRatios, showing that, despite
having all the information, models cannot completely reconstruct
financial ratios; therefore, also including financial
ratios is beneficial.
This is further demonstrated by the fact that \DatasetFinancialRatios
with raw data (\textbf{B+R}) improves performance compared with using
balance-sheet data alone (\textbf{B}), as shown in
Table~\ref{tab:catboost_results}.

Credit data (\textbf{C} and \textbf{A}) instead offer
complementary information: by themselves they perform much worse;
however, when combined with the balance-sheet
($\textbf{B}+\textbf{R}+\textbf{C}/\textbf{A}$), they offer additional improvement.
Debt information, although present in \DatasetBalanceSheet 
as well, is much more granular in \DatasetCredit and \DatasetAnaCredit. 
Note also that we did not find any clear difference between the use of
\DatasetCredit or \DatasetAnaCredit, when they are used together with accounting
variables. When they are used in isolation \DatasetAnaCredit performs better,
probably because of the presence of \pd.

The addition of company attributes provides a further boost in
predictive performance. This difference can be observed by comparing 
$\textbf{B}+\textbf{R}+\textbf{C}/\textbf{A}$ with \textbf{All (C)}
/\textbf{All (A)}. 
This is expected, as the business sector is an
important predictor of bankruptcy risk \cite{Chava2004}. For example, pharmaceutical
companies generally face a lower risk of bankruptcy, whereas airline
companies are typically more exposed to financial distress because of their
high fixed costs and sensitivity to economic cycles. Furthermore, the
sector can provide additional context for interpreting other risk
factors. For instance, a technology startup may reasonably carry
substantial debt while investing in 
innovation. Yet the same financial characteristics may have a
different interpretation for a well-established company in, say, the
electric-utility sector \cite{Dickinson2011}, whose revenues and cash flows are more stable
and predictable and may thus indicate
financial distress.
Traditionally, firm attributes—particularly the economic 
sector—have been used to segment companies and train separate models for
each group using simple statistical techniques. In our approach, by
leveraging a more complex architecture and a large dataset of firms, the
model can autonomously learn to condition the probability of bankruptcy
based on the economic sector.

As expected, including multiple data sources leads to a performance improvement. 
It is well known that predictors used in bankruptcy models must cover a wide 
spectrum of financial dimensions, including liquidity, indebtedness, profitability, 
and activity~\cite{DAMBOLENA1980, Balcaen2002}.
Furthermore, many studies explicitly argue that financial 
ratios alone are insufficient for bankruptcy prediction~\cite{Balcaen2006,Zavgren1985,MALTZ2003}. 
Notably, including both credit data sources---which might seem redundant---increases performance. 
This is likely because the credit datasets, despite some overlap, provide complementary features.
%

\subsubsection{Default Prediction}
\label{sec:experiments-default-prediction}

A somewhat different picture emerges for default prediction.
In the default-prediction task, for any dataset combination, the overall predictive accuracy 
is higher, indicating that this problem is easier
than bankruptcy prediction.

Unlike in bankruptcy prediction, credit data are more predictive
for default than balance-sheet data, with a significant difference
between the two types of data. Also in this case, combining the two
sources of data further increases prediction accuracy.
The inclusion of additional company attributes provides
benefits but the marginal improvement is smaller than that for bankruptcy. 
Including both
credit datasets (\textbf{All}) further improves the performance compared to
\textbf{All(C)} and \textbf{All(A)}, suggesting that 
the two credit data sources are complementary.
%
%
%

Taken together, these findings highlight an important distinction
between the two prediction problems. Bankruptcy prediction appears to be
driven primarily by accounting information, with credit variables
providing complementary signals. In contrast, default prediction is
driven primarily by credit information, while accounting variables
contribute additional discriminatory power.
This contrast is consistent with the different
economic nature of the two outcomes and underscores the value of
integrating heterogeneous data sources in financial risk prediction.

\subsubsection{Model Comparison}
\label{sec:experiments-model-comparison}

After analyzing how adding more data affects the performance,
we now compare how different models---ranging from simple logistic regression 
to recent tabular foundation models---are able to capture the signal of
financial distress using all the data available.

\begin{table}[h]
\centering
\caption{
F1, MCC, ROC-AUC, and PR-AUC scores of various machine learning models trained on
different datasets for default and bankruptcy prediction. Results are
reported with and without \pd. For each metric, the
best-performing value is highlighted with a blue background,
values within one standard deviation of the best result
are shaded in grey. Best results for more traditional models
are in bold.
}
\label{tab:advanced}
\resizebox{\textwidth}{!}{%
\begin{tabular}{ll|llll|llll}
\toprule
 & \textbf{Task} & \multicolumn{4}{c}{\textbf{Bankruptcy}} & \multicolumn{4}{c}{\textbf{Default}} \\
 & \textbf{Metric} & \textbf{F1} & \textbf{MCC} & \textbf{ROC-AUC} & \textbf{PR-AUC} & \textbf{F1} & \textbf{MCC} & \textbf{ROC-AUC} & \textbf{PR-AUC} \\
\textbf{Dataset} & \textbf{Model} &  &  &  &  &  &  &  &  \\
\midrule
\multirow[m]{11}{*}{\textbf{All}} & \textbf{CatBoost} & \good{\textbf{26.29 $\pm$ 0.24}} & \good{\textbf{26.73 $\pm$ 0.30}} & \textbf{91.81 $\pm$ 0.03} & \good{\textbf{17.97 $\pm$ 0.08}} & \textbf{41.46 $\pm$ 0.22} & \textbf{40.78 $\pm$ 0.22} & \bestb{94.68 $\pm$ 0.04} & \textbf{40.05 $\pm$ 0.12} \\
 & \textbf{LGBM} & 21.67 $\pm$ 0.25 & 21.91 $\pm$ 0.28 & 90.56 $\pm$ 0.05 & 12.74 $\pm$ 0.15 & 39.39 $\pm$ 0.42 & 38.51 $\pm$ 0.41 & 93.74 $\pm$ 0.03 & 36.53 $\pm$ 0.17 \\
 & \textbf{XGBoost} & 12.67 $\pm$ 0.30 & 14.79 $\pm$ 0.52 & 87.72 $\pm$ 0.04 & 5.82 $\pm$ 0.08 & 36.24 $\pm$ 0.70 & 35.77 $\pm$ 0.65 & 93.09 $\pm$ 0.16 & 27.64 $\pm$ 3.25 \\
 & \textbf{LR} & 1.69 $\pm$ 0.04 & -2.04 $\pm$ 0.21 & 40.26 $\pm$ 0.46 & 1.05 $\pm$ 0.04 & 2.40 $\pm$ 0.30 & -1.77 $\pm$ 0.70 & 36.71 $\pm$ 3.18 & 3.82 $\pm$ 0.76 \\
 & \textbf{NN} & 8.68 $\pm$ 0.71 & 7.64 $\pm$ 0.81 & 76.25 $\pm$ 0.53 & 3.38 $\pm$ 0.17 & 10.08 $\pm$ 2.40 & 9.26 $\pm$ 2.11 & 82.46 $\pm$ 1.30 & 6.46 $\pm$ 0.87 \\
 \cline{2-10}
 & \textbf{AutoGluon} & \best{26.78 $\pm$ 0.56} & \best{27.04 $\pm$ 0.45} & \best{91.92 $\pm$ 0.04} & \best{18.36 $\pm$ 0.44} & \best{41.98 $\pm$ 0.30} & \best{41.07 $\pm$ 0.28} & \good{94.64 $\pm$ 0.06} & \best{40.79 $\pm$ 0.30} \\
 & \textbf{FLAML} & 23.42 $\pm$ 0.12 & 23.86 $\pm$ 0.11 & 88.93 $\pm$ 0.46 & 14.64 $\pm$ 0.21 & 40.15 $\pm$ 0.36 & 39.43 $\pm$ 0.36 & 93.01 $\pm$ 0.44 & 38.66 $\pm$ 0.34 \\
 & \textbf{TabM} & 23.72 $\pm$ 0.18 & 23.89 $\pm$ 0.28 & 90.50 $\pm$ 0.09 & 15.27 $\pm$ 0.28 & 40.06 $\pm$ 0.38 & 39.31 $\pm$ 0.35 & 93.57 $\pm$ 0.09 & 38.24 $\pm$ 0.16 \\
 & \textbf{RealMLP} & 23.30 $\pm$ 0.21 & 23.99 $\pm$ 0.33 & 89.99 $\pm$ 0.26 & 15.07 $\pm$ 0.24 & 39.35 $\pm$ 0.72 & 38.44 $\pm$ 0.70 & 93.65 $\pm$ 0.30 & 36.58 $\pm$ 0.60 \\
 & \textbf{TabICL} & 11.59 $\pm$ 0.14 & 19.65 $\pm$ 0.16 & 89.76 $\pm$ 0.12 & 14.60 $\pm$ 0.09 & 17.60 $\pm$ 0.09 & 26.33 $\pm$ 0.09 & 93.52 $\pm$ 0.18 & 37.32 $\pm$ 0.32 \\
 & \textbf{TabPFN} & 11.41 $\pm$ 0.17 & 19.35 $\pm$ 0.21 & 88.82 $\pm$ 0.06 & 14.19 $\pm$ 0.13 & 16.69 $\pm$ 0.18 & 25.38 $\pm$ 0.14 & 92.85 $\pm$ 0.22 & 36.44 $\pm$ 0.35 \\
\bottomrule
\end{tabular}
}
\end{table}

Table \ref{tab:advanced} compares the performance of different modeling 
approaches. CatBoost emerges as a strong candidate: 
its results
are always in bold because the performance is always better compared
with other, more traditional methods.
Consistent with the literature \cite{Grinsztajn2022, McElfresh2023},
more recent gradient boosting decision trees (CatBoost and LGBM)
achieve better results compared to neural networks (NNs) and
logistic regression (LR). This is likely because standard NNs and LR struggle 
with uninformative features and attempt to learn a continuous function,
which does not always align with the structure of tabular data.
Interestingly, neural networks specifically designed for tabular data
(TabM and RealMLP) narrow this performance gap.

Notably, LR performs very badly when
%
many features are included in the dataset. 
Even though it can be suitable for analyzing companies within a specific economic sector~\cite{Altman2017}, 
LR struggles to capture the complex dynamics of a more heterogeneous pool of firms. 
This is not surprising: linearity is a stringent assumption rarely met in this context~\cite{Balcaen2006}, 
and its limitations are severely exacerbated when aggregating data across multiple economic sectors.

Within the gradient boosting family, the stark performance drop 
of XGBoost compared to CatBoost and LGBM underscores the critical 
importance of native, advanced handling of high-cardinality categorical 
features. This is especially true in bankruptcy prediction, where categorical features
(e.g., geographical information) are fundamental.

Another seemingly surprising phenomenon that we observe is that the
more recent models that we used perform worse than CatBoost, 
with the only exception being the AutoGluon ensemble of models.
In Appendix~\ref{app:advanced_drawbacks}, we provide some potential explanations; yet,
the main message is that the tabular nature and the very large dimensionality
of our financial data make CatBoost more suitable for the two
prediction problems that we study, a phenomenon observed also in other
settings~\cite{McElfresh2023}. 

Furthermore, the severe discrepancy between high AUC metrics and 
low F1/MCC scores for in-context learning models (TabICL and TabPFN) 
points to a threshold-selection issue. A possible solution could be 
to sample different class proportions within the context.

Comparing these results with other studies is difficult because
of differences in the sample, features, firm characteristics, and validation
procedure. Nevertheless, we can compare the results with the average 
reported in the recent survey of \citet{Cheraghali2023}, which included 
145 studies. They report an average ROC-AUC for most commonly used models:
91.75 for SVM, 91.43 for NN, 82.88 for RF, and 82.25 for logit.
Considering our best performing models we achieve a better performance.

\subsection{Feature Importance}
\label{sec:experiments-feature-importance}

Now we delve deeper to
understand what input features are most informative for the two
prediction tasks.
The primary tool utilized for model interpretability 
is the \emph{SHAP beeswarm plot}, which provides a measure of global 
feature importance by aggregating numerous local, 
instance-specific, evaluations. In this visualization, 
each dot represents an individual data point, creating a 
summary that simultaneously illustrates effect 
magnitude and directionality across the entire dataset. On the 
$y$-axis, features are ranked in descending order of their global 
influence. The $x$-axis represents the SHAP value, 
quantifying how much a specific feature shifts an individual 
prediction away from the model's baseline: positive (negative) values
represent an increase (decrease) of the probability of the class under
consideration (bankruptcy or default in our case). 
Furthermore, each dot 
is color-coded to reflect the raw feature value, with blue representing
low values and red indicating high ones.
Categorical features are colored gray because their 
values cannot be sorted.
Data points are stacked vertically to represent the density 
of similar effects, creating the characteristic ``beeswarm'' shape.


\begin{figure}[htb]
\centering
\includegraphics[width=\linewidth]{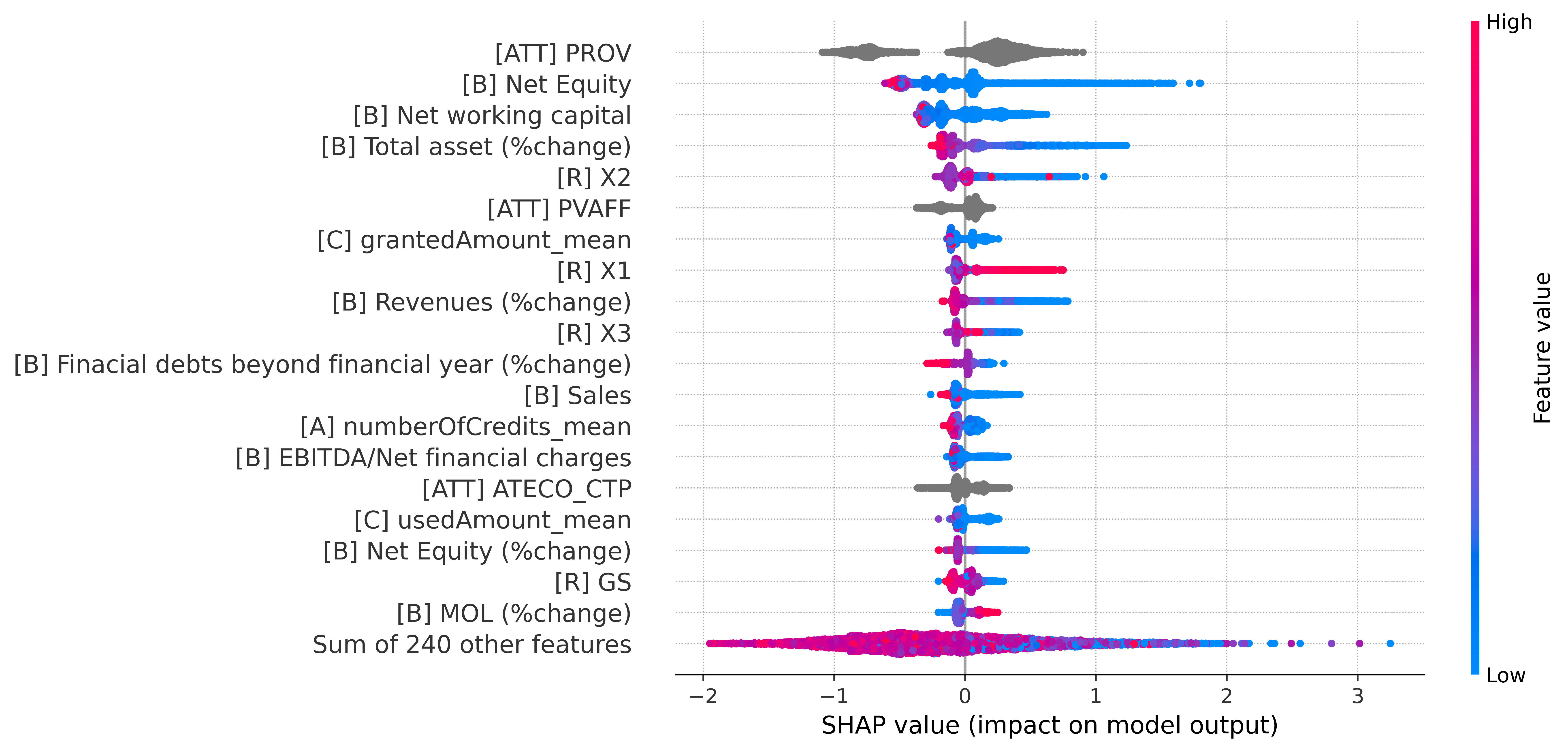}
\caption{
SHAP beeswarm plot for the Catboost model on the ``All'' dataset (bankruptcy prediction).
For beeswarm plots the features
are sorted in descending order from top to bottom. On the X-axis,
the SHAP values (importance) for the corresponding feature are reported;
negative (positive) values mean a lower (higher) default/bankruptcy probability. The
colors represent the value of the features: red for higher values, blue for lower values.
The prefixes [A], [B], [C], [R], and [ATT] indicate the dataset from which each feature originates.
}
\label{fig:bank_shap}
\end{figure}

Figure~\ref{fig:bank_shap} compares the SHAP values
obtained from the best-performing baseline model (CatBoost) for the 
bankruptcy-prediction task.
We decided to use CatBoost instead of AutoGluon because applying SHAP
on advanced models is very computationally demanding.
The most important
features belong to \DatasetAttributes, not surprisingly,
considering the improvement in the results when we include
\DatasetAttributes.
The other top-scored features come from various sources: nine from
\DatasetBalanceSheet, four from \DatasetFinancialRatios, 
three from \DatasetAttributes, two from \DatasetAnaCredit
and one from \DatasetCredit. 

The important features from \DatasetAttributes are the
geographic information (\emph{PROV} and \emph{PVAFF}) and the economic
sector (\emph{ATECO\_CTP}). A possible explanation is that the location
and the type of the activity change the interpretation of firm accounting information.
\textit{Net Equity}, the total value of a company's assets minus its
total liabilities, confirms the assumptions of classical economic theory:
firms that report low \textit{Net Equity} have a higher bankruptcy risk.
A similar effect can be observed considering \textit{Net working capital} and
percentage of change in total assets \textit{Total asset (\%change).}

Variables \textit{X1} and \textit{X2}, classic components of the Altman Z-score model~\cite{Altman1968}, 
measure short-term liquidity (Net Working Capital$/$Total 
Assets) and historical cumulative profitability (Retained
Earnings$/$Total Assets), respectively.
\citet{Altman1968, Altman2013} reported a positive coefficient for all
the ratios in the Z-score model.
The analysis of feature importance reveals divergent
predictive dynamics. \textit{X2} adheres to traditional economic theory,
where low or negative values increase the risk of bankruptcy, although
the relationship is not strictly linear.
\textit{X1}, instead, exhibits counterintuitive behavior:
for \textit{X1}, it is the elevated values that drive the model toward a 
bankruptcy prediction.
Interestingly, although \citet{Altman1968} found \textit{X1} and \textit{X2}
to be the least significant features, our model reveals the opposite, ranking 
them higher in importance than the other Altman ratios. 
Moreover, when the same authors 
re-estimate the Z-score coefficient on newer data they found out that
\emph{X1} has much more importance than that indicated originally~\cite{Altman2013}, therefore
a possible explanation could be that the relationship between financial ratios and 
bankruptcy is changing over time.
Our analysis is more
in line with the estimated importance made by \citet{Joy1975}, who highlight
a possible feature-importance misinterpretation by \citet{Altman1968}. 
According to
\citet{Joy1975}, the \emph{X3} is the most important feature, \emph{X2} the
second one, and \emph{X1} the third one (considering that we do not include
\emph{X4} in our analysis).
\citet{Grice2001} further confirm the importance of \emph{X2}. 


\begin{figure}[htb]
\centering
\includegraphics[width=\linewidth]{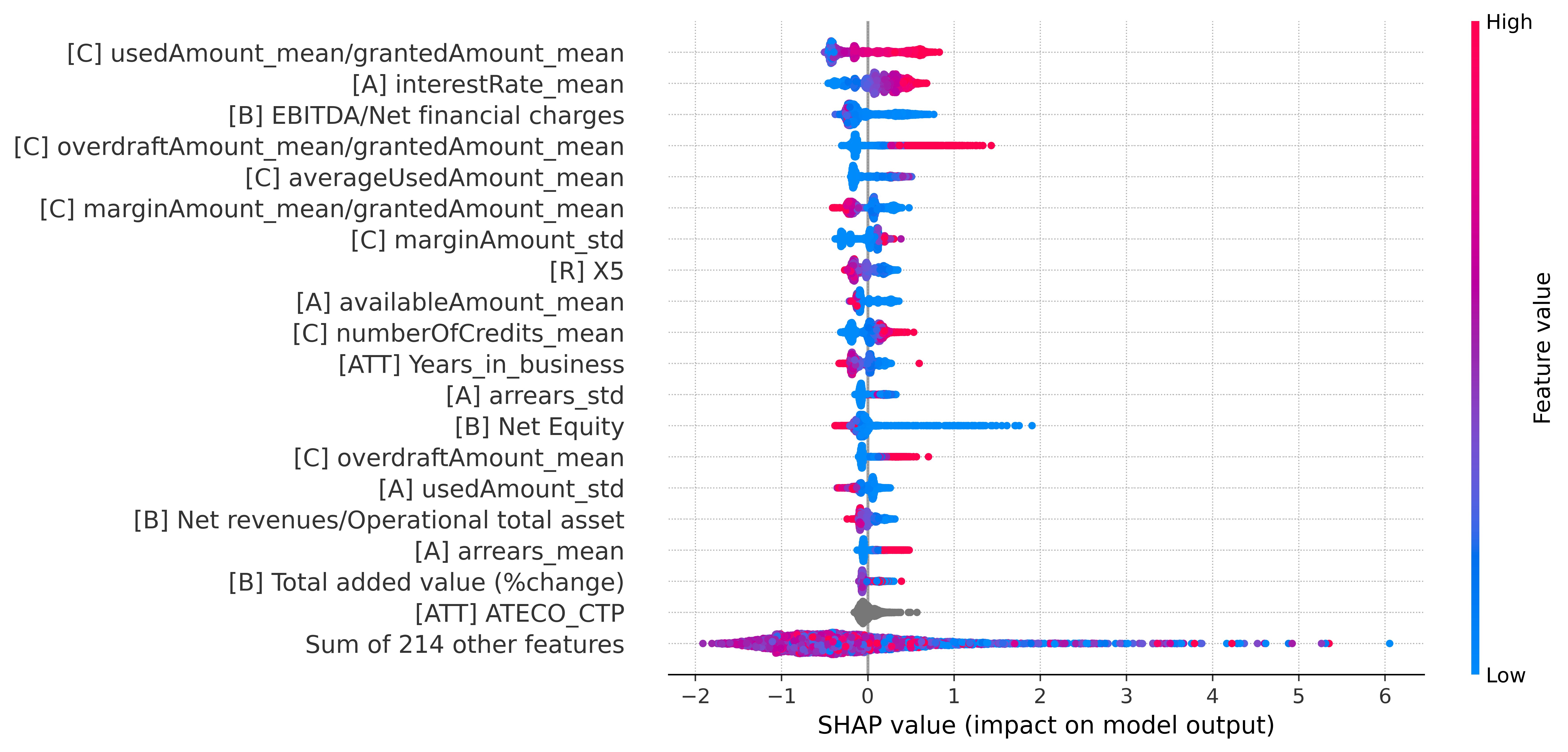}
\caption{
SHAP beeswarm plot for the Catboost model on the ``All'' dataset (default prediction).
For beeswarm plots the features
are sorted in descending order from top to bottom. On the X-axis,
the SHAP values (importance) for the corresponding feature are reported;
negative (positive) values mean a lower (higher) default/bankruptcy probability. The
colors represent the value of the features: red for higher values, blue for lower values.
The prefixes [A], [B], [C], [R], and [ATT] indicate the dataset from which each feature originates.
}
\label{fig:default_shap}
\end{figure}

Turning to default prediction, Figure~\ref{fig:default_shap} illustrates the most 
important features selected by the CatBoost model. Most of the predictive features 
stem from \DatasetCredit and \DatasetAnaCredit (seven and six features, respectively). 
Additionally, three of the top features originate from \DatasetBalanceSheet, and
two from \DatasetFinancialRatios. This aligns with the results 
discussed in Section~\ref{sec:experiments-default-prediction}: datasets that yield 
greater model accuracy inherently provide the most important predictive features.

Four of the most predictive features for default are the novel ratios introduced in 
this study. As discussed in Section~\ref{sec:preprocessing}, 
we normalized each absolute amount (e.g., \textit{overdraftAmount} 
or \textit{usedAmount}) by the total \textit{grantedAmount}. The most 
predictive feature overall is the usage ratio 
(\textit{usedAmount} $/$ \textit{grantedAmount}), where a higher ratio 
correlates with an increased probability of default. Another key 
ratio among the top features is the normalized overdraft 
(\textit{overdraftAmount}$/$\textit{grantedAmount})---the 
amount drawn beyond the granted limit. These results corroborate 
the findings of \citet{Norden2010}, underscoring the tight relationship 
between account activity and borrower risk. The fact that these relative 
proportions possess higher predictive power than their absolute monetary 
values suggests that a firm's debt situation is better understood through 
its credit-utilization behavior; moreover, this formulation naturally 
normalizes the data across different firm sizes.

The second most important feature is \emph{interestRate}, where higher 
rates are strongly associated with an increased likelihood of default. 
This relationship is likely bidirectional. On one hand, as demonstrated
empirically by \citet{Norden2010}, banks impose higher interest rates on
riskier firms. On the other hand, this increased cost
of debt further strains the firm's liquidity, thereby exacerbating the 
default probability itself.

The fifth most important feature is the standard deviation of the margin 
amount (\textit{marginAmount\_std}). This indicates that firms with higher 
margin variability tend to default more often, though the SHAP values show 
this trend is not completely linear (red and blue values are somewhat 
interleaved). A plausible explanation is that the standard deviation 
serves as an early-warning signal that precedes shifts in the mean. When a 
firm begins to face financial instability, its credit use and margins may 
fluctuate drastically. This volatility increases the standard deviation 
long before the firm's average margin definitively drops. Even though prior 
studies occasionally use the standard deviation of financial 
indicators \cite{DAMBOLENA1980}, this approach is not widespread. Our 
findings demonstrate its utility when applied to 
credit-line behavioral data.

Outside the credit datasets we have two important features: 
\emph{EBITDA$/$Net financial charges} and \emph{Years\_in\_business}. 
The former---often referred to as the interest coverage ratio---measures 
a firm's ability to pay its debt using its operating 
profitability. As expected, lower values indicate that the company 
generates insufficient earnings to comfortably cover its 
interest expenses, significantly increasing the default probability 
(a trend similarly observed in our bankruptcy prediction task). 
Finally, \emph{Years\_in\_business} confirms that younger firms 
generally face a higher risk of default.


Moreover, eleven features (of nineteen) are identified
among the most important features in both tasks. 
This highlights, once
more, that, despite being related, the two tasks are highly different.
We can also notice that some features reveal a clear nonlinear
relationship with the prediction, for example \textit{X2} (
Retained Earnings \textbackslash Total Assets) for bankruptcy and 
\textit{marginAmount\_std} for
default prediction. This is in line with the findings of 
Section~\ref{sec:experiments-model-comparison}, where we found that
nonlinear models (e.g., CatBoost) are better suited to
differentiate between healthy and distressed firms.
This demonstrates, from another point of view, the non-linearity
of financial distress prediction.


Finally, we observe for both tasks that
although individual low-importance features exhibit 
negligible SHAP values, their cumulative contribution is comparable to that 
of the top predictors. 
The model distributes the predictive 
responsibility across a large number of weak but collectively informative variables. 
The additivity property among features of SHAP~\cite{Lundberg2017} means that even very small individual contributions 
can accumulate to a substantial effect, highlighting from another perspective 
the need for a broad set of features to predict financial distress. Also
\citet{Jones2017} observed a similar importance dispersion across different features.

\subsection{Benchmarking Against the Baseline Probability of Default}


We have examined the role of different data sources, individual features, 
and models in shaping predictive performance. We now turn to evaluating the 
practical relevance of our approach by comparing it with the probability of 
default (\pd) currently used by banks.

We compare models trained on the ``All'' dataset
to assess whether our methodology provides added
value beyond existing risk assessments.
We also compare the \pd feature with models
trained on the ``All'' dataset without that feature,
to assess whether our methodology can replace this
risk indicator.
For a broad comparison between 
\pd and our methodology we use all the metrics mentioned before.

As the analysis will reveal, the severe class imbalance inherent in the 
dataset naturally constrains the baseline (\pd) and all the models. 
Nevertheless, our proposed framework demonstrates superior predictive capabilities 
compared to the standard baseline \pd, whether or not \pd is included 
as a feature. 


\begin{table}[htb]
\centering
\caption{Performance comparison using the banks' default probability (\textit{probabilityOfDefault}). Reported metrics include F1-Score, MCC, ROC-AUC, and PR-AUC. Classification metrics are computed using a class-assignment probability threshold of~0.5.}
\label{tab:pd_models}
\begin{tabular}{llcccc}
\toprule
\textbf{Group} & \textbf{Model} & \textbf{F1} & \textbf{MCC} & \textbf{ROC-AUC} & \textbf{PR-AUC} \\
\midrule
\multirow{8}{*}{\textbf{All (w\textbackslash o)}} & AutoGluon & 37.84 & 39.25 & 94.56 & 41.31 \\
 & CatBoost & 36.03 & 37.71 & 93.68 & 39.83 \\
 & Flaml & 36.01 & 37.56 & 93.10 & 40.36 \\
 & LGBM & 35.32 & 36.69 & 92.14 & 38.56 \\
 & RF & 38.00 & 38.47 & 93.77 & 38.76 \\
 & Realmlp & 35.12 & 37.15 & 93.80 & 38.71 \\
 & Tabm & 34.71 & 36.54 & 93.49 & 39.14 \\
 & XGBoost & 35.62 & 37.24 & 92.83 & 38.85 \\
\midrule
\multirow{8}{*}{\textbf{All}} & AutoGluon & 37.64 & 39.58 & 94.96 & 42.58 \\
 & CatBoost & 36.22 & 38.22 & 94.15 & 40.98 \\
 & Flaml & 36.58 & 38.44 & 93.88 & 41.05 \\
 & LGBM & 35.48 & 37.24 & 92.65 & 39.39 \\
 & RF & 37.31 & 38.37 & 94.20 & 39.23 \\
 & Realmlp & 35.22 & 37.23 & 94.25 & 39.40 \\
 & Tabm & 35.04 & 37.26 & 93.96 & 39.82 \\
 & XGBoost & 35.55 & 37.57 & 93.26 & 39.46 \\
\midrule
\multirow{1}{*}{\textbf{Baseline}} & \pd & 14.03 & 14.56 & 87.20 & 13.33 \\
\bottomrule
\end{tabular}
\end{table}

Starting with metrics, Table~\ref{tab:pd_models} compares the predictive performance of the
\pd baseline with our top-performing machine learning models,
using several metrics. 
The results demonstrate that all evaluated models consistently outperform the 
baseline across all the metrics, even when trained 
without the \pd feature. This suggests that our 
methodology could have a highly positive effect on modern credit scoring practices.

\begin{figure}[htb]
\centering
\begin{subfigure}{0.32\textwidth}
    \centering
    \includegraphics[width=\linewidth]{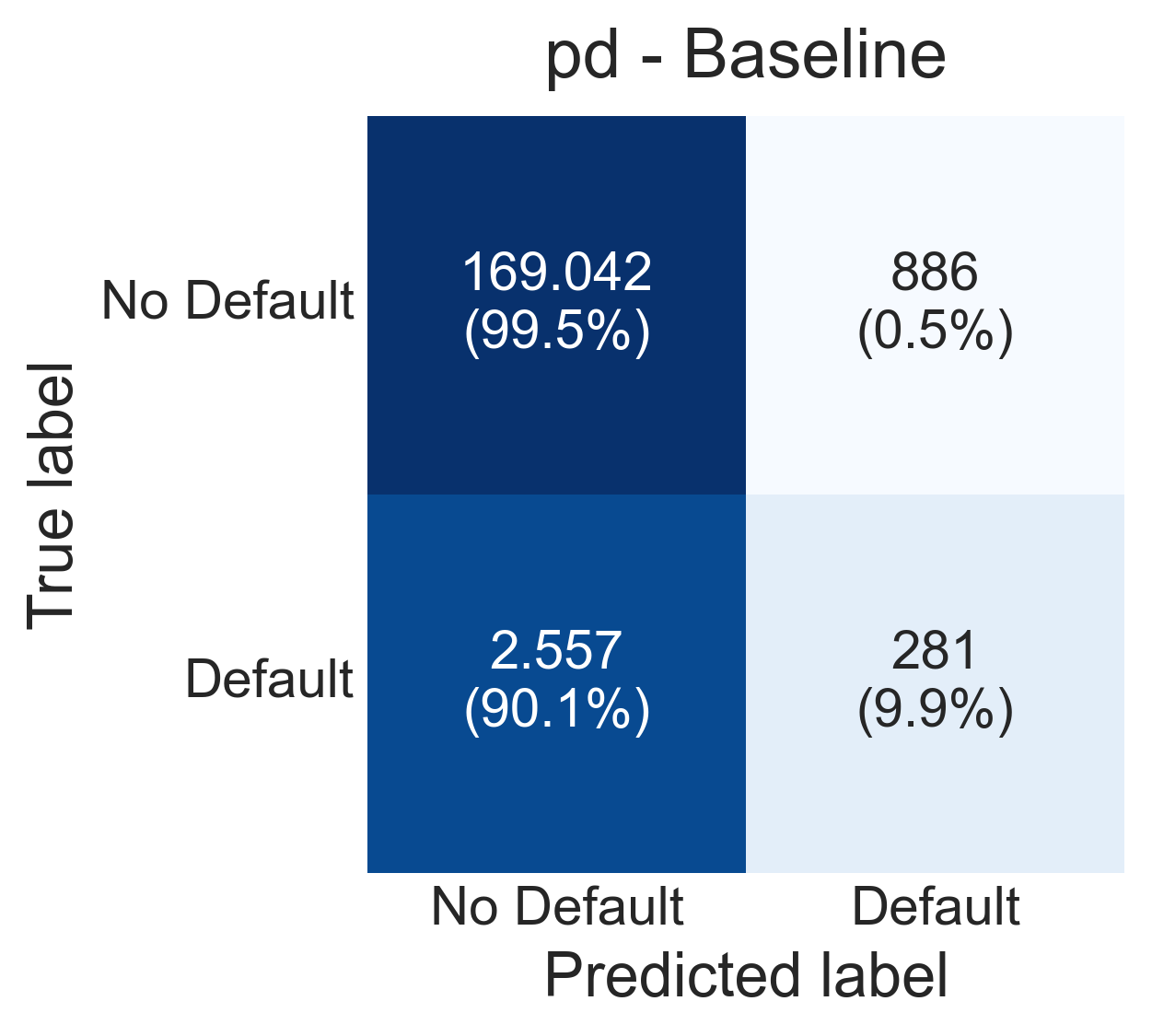}
    \caption{\textit{pd}}
    \label{fig:cm_pd}
\end{subfigure}
\hfill
\begin{subfigure}{0.32\textwidth}
    \centering
    \includegraphics[width=\linewidth]{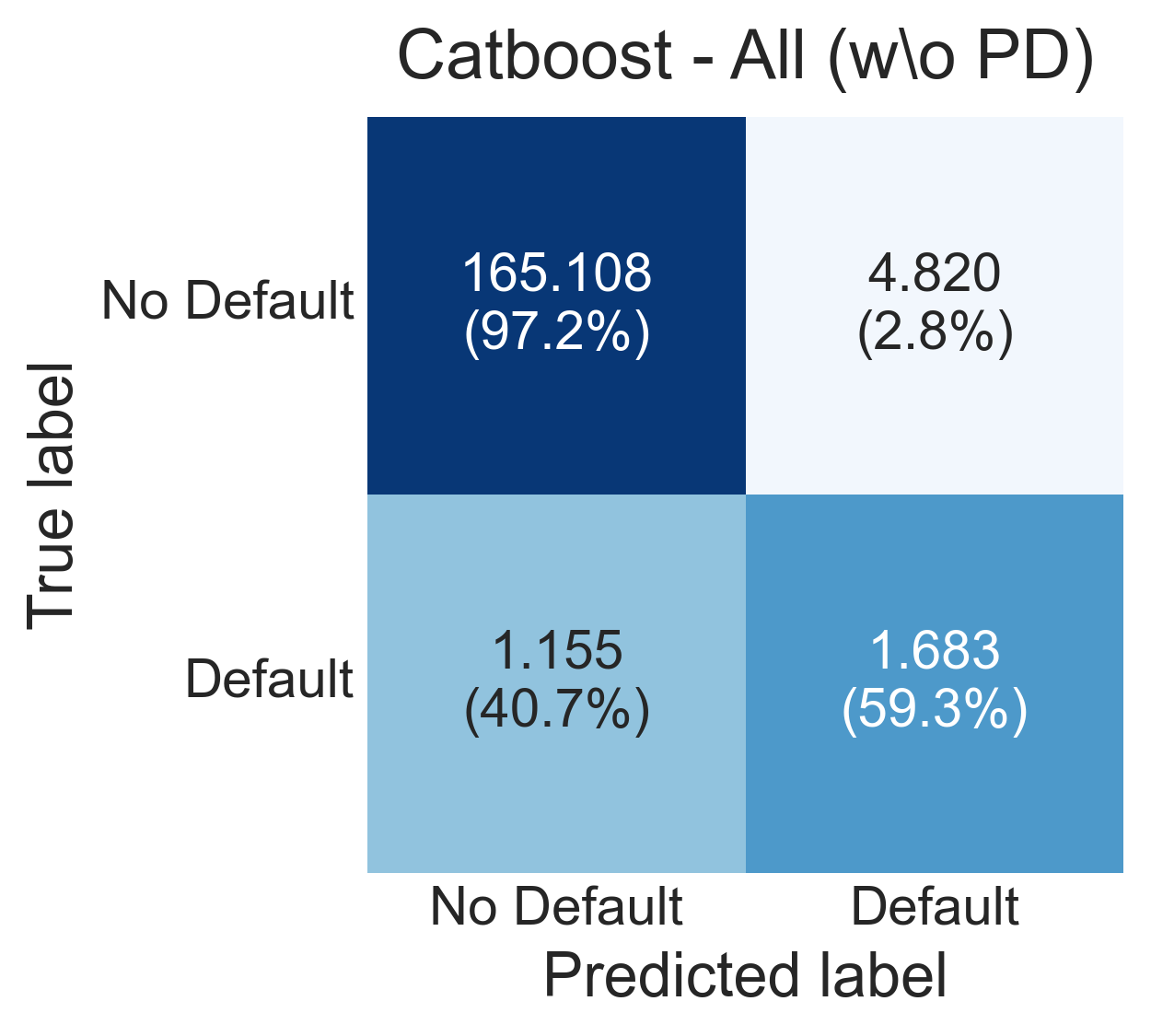}
    \caption{\textit{CatBoost without PD}}
    \label{fig:cm_tabpfn_np}
\end{subfigure}
\hfill
\begin{subfigure}{0.32\textwidth}
    \centering
    \includegraphics[width=\linewidth]{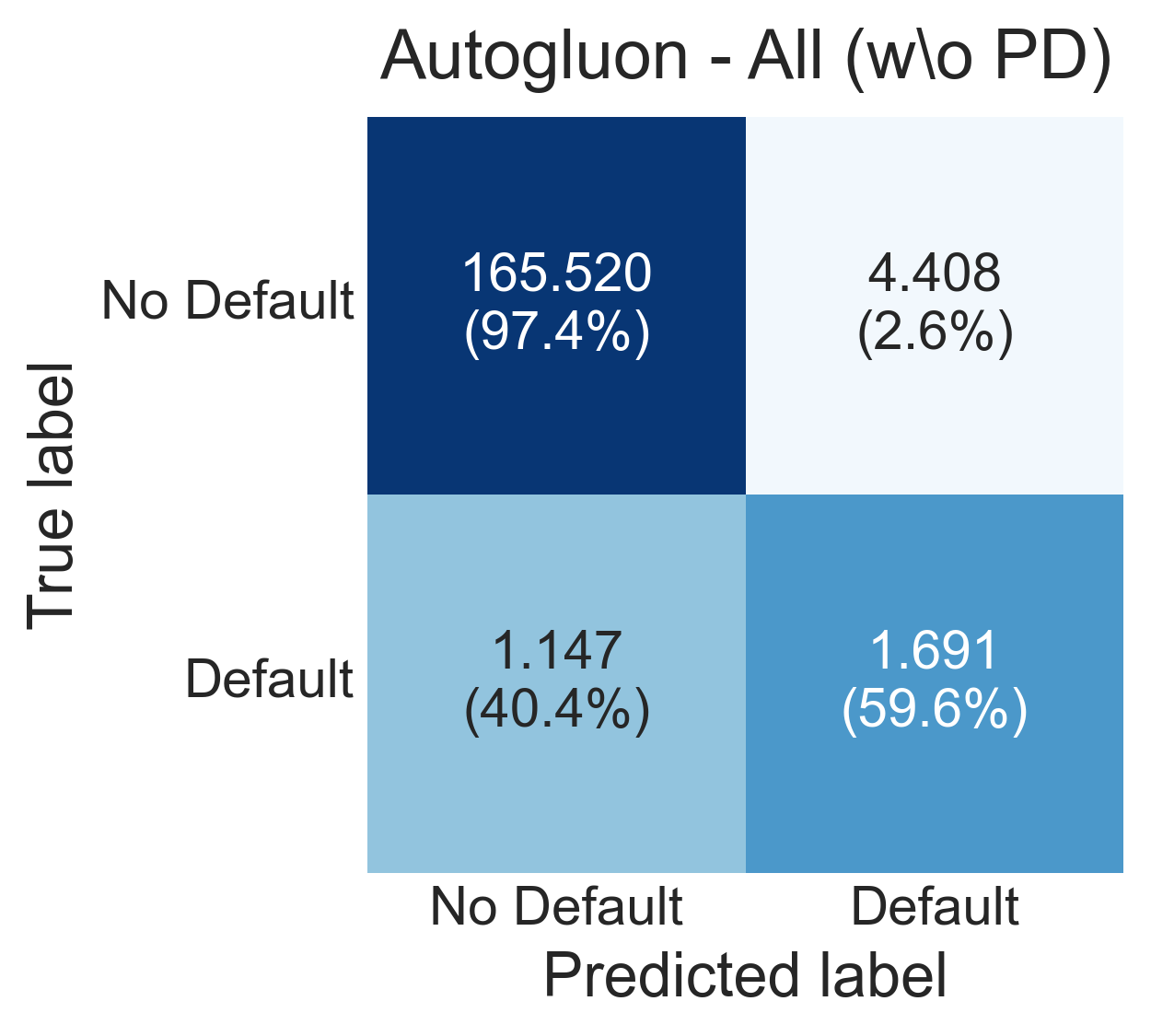}
    \caption{\textit{AutoGluon without PD}}
    \label{fig:cm_tabpfn}
\end{subfigure}
\caption{
Comparison of confusion matrices for the \textit{pd} baseline 
and CatBoost and AutoGluon, both trained without the \textit{pd} feature.
All firms with a predicted probability greater than 0.5 are classified as defaulted.
}
\label{fig:cm_comparison}
\end{figure}

Let us understand better why we obtain this difference in performance.
In practice, evaluating the probability of default aims to accurately identify 
the majority of future defaults while minimizing the number of false positives. 
To understand how effectively this goal is met, Figure~\ref{fig:cm_comparison} 
illustrates the differences in classification behavior between the \textit{pd} 
probability and our best-performing models: CatBoost and AutoGluon. 
The \textit{pd} baseline exhibits highly 
conservative behavior, classifying almost all firms as low-risk. This results in a 
large number of false negatives and very few false positives. By correctly identifying 
only 281 defaulted firms (a mere 9.9\% of the total defaults), its practical 
applicability is severely limited. Conversely, the CatBoost model correctly 
identifies 1,683 defaulted firms, albeit at the cost of a somewhat higher false positive rate. 
Given that Type II errors (missed defaults) are typically far more costly in financial 
risk assessment, our model's ability to identify a 
larger fraction of 
actual defaults represents a significant practical advantage. Specifically, the model 
correctly captures 59.3\% of all defaulted firms while still accurately classifying 
98\% of the solvent ones. AutoGluon, the best performing AutoML framework on our 
dataset, still reduces
both false positives and false negatives with respect to CatBoost, but at the cost of 
computational resources and complexity.
\bigskip

Overall, in this section, we presented the detailed results of our experimental analysis. 
Across the different experimental settings, a consistent pattern emerges: 
default and bankruptcy prediction are two related yet distinct tasks. 
Although they share methodological similarities, they differ markedly in
terms of predictive performance and the relevance of specific feature groups.

\section{Conclusions and Future Work}
\label{sec:conclusion}

In this work, we investigated financial distress prediction in Italian
firms by integrating multiple data sources and evaluating a diverse set
of machine learning models, demonstrating how stakeholders can enhance
their predictive systems. We rely on a dataset
that is several orders of magnitude larger than those commonly 
used in the literature \cite{Cheraghali2023}, comprising over 5.3
million firm-year 
observations across a 15-year period. Beyond its scale, the 
dataset is distinctive in its richness: to the best of our 
knowledge, this is the first study to jointly incorporate 
balance-sheet variables, Altman-style financial ratios, 
granular credit information, and firm-level attributes.
Integrating diverse data sources and advanced 
models~\cite{Grice2001,Altman2010,Filipe2016,Gupta2018b,Ciampi2021}, 
is crucial when predicting financial distress in 
heterogeneous corporate segments, especially 
given the noisier accounting disclosures of smaller
firms~\cite{Beaver2012,Ciampi2018,Ciampi2021,daSilvaMattos2024};
this approach remains surprisingly rare in the existing literature.

Our results confirm that predicting corporate default and 
bankruptcy remains a challenging task, despite advances
in modern machine learning. Notably, predictive performance 
is systematically higher for default than for bankruptcy, 
even though the literature has historically focused on the 
latter~\cite{Kuizinien2022}. This suggests that bankruptcy presents a more 
difficult classification problem, potentially because of more 
severe class imbalance or because the underlying financial 
signals distinguishing bankrupt firms are inherently 
weaker and noisier~\cite{HernandezTinoco2013}.

Traditional financial ratios \cite{Altman1968, Barboza2017} 
remain strong individual predictors, achieving performance
comparable to a much wider set of accounting variables
using fewer features.
Furthermore, our findings 
demonstrate that combining all data sources (balance-sheet 
variables, ratios, credit information, and firm attributes) 
is essential for maximizing predictive accuracy. 
We empirically demonstrate that financial distress is a multifaceted
phenomenon, corroborating the findings of previous
studies~\cite{Balcaen2006, Edmister1972} and extending them beyond
financial ratios by incorporating additional data sources.
Interestingly, financial ratios perform well in predicting bankruptcy
but contribute less to default prediction.
This highlights a promising direction for 
future research: the development of financial ratios 
tailored specifically to default risk. 
As an initial step in this direction, we developed new 
credit-based ratios that emerged as strong predictors 
in our SHAP analysis.

Regarding model selection, CatBoost outperformed most alternatives, 
particularly when handling numerous categorical variables. 
AutoGluon showed slightly better performance but it introduced
significant computational complexity and obscured interpretability. 
Because explainability is critical in real-world financial 
applications, decision-tree--based algorithms remain preferable 
for industry deployment. To this end, a SHAP-based analysis 
provided further insight into model behavior. The relative 
importance of specific features differs substantially between 
bankruptcy and default, reflecting the distinct economic mechanisms 
driving each outcome. Most feature-importance results align with 
prior literature, though unexpected relationships---such as the 
effect of \emph{X1} on bankruptcy risk---warrant further investigation.

Crucially, we compared our framework against the probability 
of default (\pd), which is currently used by financial institutions. 
Although the \pd feature carries strong predictive information, 
models trained on our full feature set (both with and without 
the inclusion of \pd) consistently achieved higher predictive 
accuracy. This demonstrates that our approach captures 
additional, non-redundant signals, offering a valuable 
complement that can enhance existing internal risk-assessment 
and supervisory frameworks.

These findings open several avenues for future research. 
First, our experiments highlighted that varying training 
and test years can yield significantly different results. 
The literature currently lacks a well-defined temporal 
validation pipeline; establishing rigorous protocols for 
historical data inclusion and test-year selection remains 
an urgent open question. Second, predictive frameworks 
could benefit from explicit temporal modeling, such as 
sliding-window training \cite{Chakraborty2017}, 
autoregressive features, or sequential models (e.g., RNNs).

Finally, the observed performance degradation when including 
older data suggests potential data obsolescence, which could be 
driven by macroeconomic shifts. Future work could address 
this by applying time-decay weighting to older observations, 
similar to \citet{Sun2017}, or by directly incorporating 
macroeconomic variables, such as GDP growth 
indicators \cite{Kim2020}, or averages of industry-level financial ratios 
\cite{Edmister1972} into the feature space.

In summary, integrating heterogeneous financial data 
with robust modeling techniques provides a 
powerful framework for predicting corporate financial distress. 
Future research should prioritize handling temporal dynamics, 
expanding the feature space, 
and adopting evaluation frameworks with decision-making implications. 
These improvements will 
drive the development of more robust, interpretable, and 
deployable models for assessing default and bankruptcy risk.

\ifnum\theblind=0\relax
  \printcredits
\fi

\section*{Declaration of generative AI and AI-assisted technologies in the manuscript preparation process}
\label{sec:genai}

During the preparation of this work the author(s) used Grok and Gemini to assist with editing the manuscript and checking it against the journal submission guidelines. After using this tool, the author(s) reviewed and edited the content as needed and take full responsibility for the content of the published article.

\printbibliography

\appendix
\section{Bankruptcy and Default}
\label{app:bankruptcy-default}

Although bankruptcy and default are both forms of financial distress,
predicting them involves two distinct tasks with different characteristics.
Most related research 
has focused on bankruptcy prediction;
yet companies often signal
their financial problems to the banking system much earlier by entering banking default.
Entering a default state is a strong signal of a company’s failure: 
typically banks do not finance 
a defaulted company.

Next, we provide more details about these two notions, default and bankruptcy.
Even though
the descriptions we provide here refer to the Italian (and to a large 
extent European) environment, the
notions for other countries are similar.

\subsection{Bankruptcy}

Bankruptcy is the concept best known to the public, and refers to the situation
in which the firm ceases its business and it is unable to continue the
production activity, as a result of a legal ruling. This information
is maintained in public registers. For example, in Italy the register is
held by the chambers of commerce.

The main circumstances we consider when classifying a firm as bankrupt are as follows:

\begin{itemize}
\item \textbf{Composition with creditors:}
A court-supervised insolvency procedure aimed at
restructuring debts, satisfying creditors, and avoiding judicial
liquidation through business continuity or asset liquidation.
\item \textbf{Judicial liquidation / bankruptcy:}
A formal insolvency procedure initiated
by a court ruling, leading to the compulsory liquidation of a firm's
assets under the supervision of a court-appointed trustee.
\item \textbf{Compulsory administrative liquidation}
A specialized
administrative insolvency procedure ordered by a public authority rather
than a civil court, applicable to specific regulated entities, such as
financial institutions or cooperatives.
\item \textbf{Company dissolution and liquidation}
The process of terminating a company's
operations, liquidating its assets, and settling its outstanding
liabilities, ultimately leading to the termination of its existence as a
legal entity.
\end{itemize}


\subsection{Adjusted Default}
Traditionally, a firm is considered in default by an individual
financial institution when it fails to meet its contractual obligations
toward that specific lender. However, to capture a firm's overall
creditworthiness across the entire banking sector, this paper adopts the
concept of \emph{adjusted default},
a system-wide supervisory metric defined by the Bank of Italy\footnote{For detailed technical specifications and regulatory
methodologies refer to \url{https://www.bancaditalia.it/pubblicazioni/condizioni-rischiosita/STACORIS_note-met.pdf}} based on
aggregated data from the Central Credit Register.
This classification accounts for both severe individual impairment
signals (such as bad loans) and aggregate exposure thresholds across the
entire banking sector.

By aggregating data from all financing institutions, this system-wide
metric eliminates individual lender-bias, captures early cross-bank
contagion effects, and severely restricts access to new credit. However,
although default reflects acute financial distress, it does not
automatically result in court-declared bankruptcy, as firms may
restructure, endure in a state of prolonged distress, or recover without
triggering formal judicial insolvency.

\section{Data}
\label{app:data}


In this section we report the details of our dataset, in terms of features and observations
present across the different years.



\begin{table}[htb]
\centering
\caption{
Number of firms included in each dataset, reported by year, for the
bankruptcy prediction task.
R denotes financial ratios dataset, C refers to the \DatasetCredit 
dataset, and A corresponds to the \DatasetAnaCredit dataset.
}
\label{tab:counts_bank}
\resizebox{\textwidth}{!}{
\begin{tabular}{llrrrrrrrrrrrrrrrr}
\toprule
 & \textbf{Year} & \textbf{2010} & \textbf{2011} & \textbf{2012} & \textbf{2013} & \textbf{2014} & \textbf{2015} & \textbf{2016} & \textbf{2017} & \textbf{2018} & \textbf{2019} & \textbf{2020} & \textbf{2021} & \textbf{2022} & \textbf{2023} & \textbf{2024}\\
\textbf{Dataset} & \textbf{State} &  &  &  &  &  &  &  &  &  &  &  & &  &  & \\
\midrule
\multirow[t]{2}{*}{\textbf{B}} & \textbf{Healthy} & 296,763 & 308,475 & 317,128 & 327,254 & 336,573 & 348,652 & 356,461 & 357,639 & 355,851 & 349,801 & 340,512 & 329,322 & 319,158 & 309,567 & 284,737\\
 & \textbf{Bankr.} & 1,197 & 1,807 & 2,321 & 2,095 & 1,865 & 1,926 & 2,160 & 3,154 & 4,313 & 3,478 & 2,888 & 3,195 & 3,615 & 3,989 & 3,517 \\
\midrule
\multirow[t]{2}{*}{\textbf{C}} & \textbf{Healthy} & 348,424 & 365,097 & 377,506 & 390,641 & 406,265 & 425,195 & 446,887 & 469,197	 & 483,122 & 469,017 & 455,497 & 443,055 & 426,895 & 406,946 & 387,861 \\
 & \textbf{Bankr.} & 1,317 & 2,366 & 3,207 & 3,148 & 2,996 & 3,207	 & 3,559 & 4,947 & 6,652 & 5,132 & 4,793 & 4,707 & 5,418 & 5,983 & 5,845\\
 \midrule
\multirow[t]{2}{*}{\textbf{A}} & \textbf{Healthy} & - & - & - & - & - & - & - & - & 500,788 & 474,339 & 441,988 & 411,637 & 382,051 & 350,282 & 327,415 \\
 & \textbf{Bankr.} & - & - & - & - & - & - & - & - & 6,949 & 5,217 & 4,646 & 4,318 & 4,898 & 5,069 & 4,948 \\
\bottomrule
\end{tabular}
}
\end{table}

\begin{table}[htb]
\centering
\caption{
Number of firms included in each dataset, reported by year, for the default prediction task.
R denotes financial ratios dataset, C refers to the \DatasetCredit
dataset, and A corresponds to the \DatasetAnaCredit dataset.
}
\label{tab:counts_default}
\resizebox{\textwidth}{!}{
\begin{tabular}{llrrrrrrrrrrrrrrrr}
\toprule
 & \textbf{Year} & \textbf{2010} & \textbf{2011} & \textbf{2012} & \textbf{2013} & \textbf{2014} & \textbf{2015} & \textbf{2016} & \textbf{2017} & \textbf{2018} & \textbf{2019} & \textbf{2020} & \textbf{2021} & \textbf{2022} & \textbf{2023} & \textbf{2024}\\
\textbf{Dataset} & \textbf{State} &  &  &  &  &  &  &  &  &  &  &  &  \\
\midrule
\multirow[t]{2}{*}{\textbf{B}} & \textbf{Healthy} & 229,757 & 232,827 & 233,380 & 235,360 & 242,105 & 255,627 & 271,635 & 279,861 & 278,940 & 270,063 & 267,291 & 252,898 & 238,212 & 225,512 & 202,719\\
 & \textbf{Default} & 7,475 & 11,442 & 12,326 & 11,210 & 8,571 & 7,317 & 6,310 & 6,647 & 6,088 & 4,516 & 4,572 & 3,863 & 3,690 & 3,786 & 3,312 \\
\midrule
\multirow[t]{2}{*}{\textbf{C}} & \textbf{Healthy} & 229,757 & 232,827 & 233,380 & 235,360 & 242,105 & 255,627 & 271,635 & 279,861 & 278,940 & 270,063 & 267,291 & 252,898 & 238,212 & 225,512 & 202,719 \\
 & \textbf{Default} & 7,475 & 11,442 & 12,326 & 11,210 & 8,571 & 7,317 & 6,310 & 6,647 & 6,088 & 4,516 & 4,572 & 3,863 & 3,690 & 3,786 & 3,312\\
 \midrule
\multirow[t]{2}{*}{\textbf{A}} & \textbf{Healthy} & - & - & - & - & - & - & - & - & 341,821 & 324,827 & 314,928 & 297,557 & 277,941 & 257,508 & 237,159 \\
 & \textbf{Default} & - & - & - & - & - & - & - & - & 8,812 & 6,550 & 6,474 & 5,560 & 5,274 & 5,321 & 4,854 \\
\bottomrule
\end{tabular}
}
\end{table}

Tables~\ref{tab:counts_bank} and~\ref{tab:counts_default} 
report the annual number of healthy and distressed (i.e., bankrupt or in
default) firms.
Each column reports the number of firms in each dataset, 
divided according to their status in the following year 
(healthy or financially distressed). For example, the column 
corresponding to the first year (2010) in Table~\ref{tab:counts_bank}
for the accounting dataset (B) 
shows that 1,197 firms went bankrupt in 2010 and
296,763 did not.

{
\scriptsize
\begin{longtable}{p{0.26\textwidth} p{0.68\textwidth}}
\caption{Description of financial, operational, and growth indicators utilized for the analysis.}
\label{tab:balance_features} \\
\toprule
\textbf{Name} & \textbf{Description} \\
\midrule
\endfirsthead

\multicolumn{2}{c}%
{{\bfseries \tablename\ \thetable{} -- continued from previous page}} \\
\toprule
\textbf{Name} & \textbf{Description} \\
\midrule
\endhead

\midrule
\multicolumn{2}{r}{{Continued on next page}} \\
\bottomrule
\endfoot

\bottomrule
\endlastfoot

Net Working Capital & Difference between current assets and current liabilities, indicating short-term liquidity and operational efficiency. \\
Total Asset & Sum of all short-term and long-term assets held by the firm, representing its total resource base. \\
Retained Earnings & Cumulative net income retained in the company rather than distributed as dividends to shareholders. \\
Earnings Before Taxes & Company's profitability before accounting for corporate income tax expenses. \\
Sales & Total operating revenues generated from the company's core business activities. \\
Share Capital (\textit{capit\_}) & Total amount of equity capital provided by shareholders. \\
Financial Debts (\textit{df}) & Total interest-bearing financial obligations owed by the firm. \\
Net Equity (\textit{pn}) & Total assets minus total liabilities, representing the net worth of the company. \\
Revenues (\% change) & Annual percentage variation in total revenues, reflecting top-line expansion or contraction. \\
ROA & Return on Assets. Net income divided by total assets, measuring overall asset profitability. \\
Margin on Revenues & Ratio of operating income to total revenues, reflecting pricing strategy and direct cost control. \\
Operating Costs / Production Value & Incidence of operating expenses on the total value of production, indicating operational efficiency. \\
MOL / Production Value & EBITDA as a percentage of production value, capturing gross operating profitability. \\
MOL / Operational Added Value & Proportion of operational added value effectively converted into gross operating margin. \\
Operational Added Value (per capita) & Operational added value divided by the number of employees, measuring average workforce productivity. \\
Liquidity (short term) & Ability of the firm to cover short-term liabilities using its most liquid short-term assets. \\
Net Equity / Financial Debts & Leverage ratio comparing shareholders' equity to interest-bearing debt, indicating financial structure stability. \\
Bank Fin. Debts (+ics) / Total Fin. Debts & Proportion of overall financial debt strictly owed to banking institutions. \\
Financial Expenses / MOL & Measures the burden of debt service relative to gross operating margin (interest coverage capability). \\
Employees (\% change) & Annual percentage variation in the company's workforce size. \\
EBITDA / Net Financial Charges & Interest coverage ratio evaluating how easily the firm can pay financial expenses from operating profits. \\
Production Value (\% change) & Annual percentage variation in the overall value of production generated by the firm. \\
Operating Added Value (\% change) & Annual percentage variation in the value directly created by core operating activities. \\
Current Profit (\% change) & Annual percentage variation in current profitability over the preceding financial year. \\
Net Operating Invested Capital & Capital effectively tied up in the core operating activities of the business. \\
Fin. Debts Beyond Financial Year (\% change) & Annual variation in long-term financial liabilities (maturity $> 1$ year). \\
Fin. Debts Within Financial Year (\% change) & Annual variation in short-term financial liabilities (maturity $\le 1$ year). \\
ROE Before Taxes & Return on Equity calculated using pre-tax income to isolate operational and financial performance from tax effects. \\
ROI Before Taxes & Return on Investment calculated using pre-tax operating income. \\
Total Added Value (\% change) & Annual percentage variation in the total added value generated by the firm. \\
ROI Before Extr. Components and Taxes & Return on Investment excluding extraordinary items and taxes, reflecting pure core operational returns. \\
Current Operating ROA & Return on Assets based exclusively on income generated from current operations. \\
Operational Turnover & Efficiency ratio measuring the revenues generated per unit of operational assets. \\
Margins / Operational Total Asset & Profitability metric relating operating margins directly to the assets involved in core operations. \\
Net Revenues / Operational Total Asset & Turnover of the operational assets, reflecting the efficiency of the core asset base in driving sales. \\
Operational Added Value / Production Value & Percentage of production value that successfully translates into added value. \\
MOL (\% change) & Annual percentage variation in EBITDA. \\
Total Asset (\% change) & Annual percentage variation in total assets, indicating the pace of firm expansion or downsizing. \\
Working Capital (\% change) & Annual variation in the firm's working capital levels. \\
Net Equity (\% change) & Annual variation in shareholders' equity, reflecting profit retention or new capital injections. \\
ROE & Return on Equity. Net income divided by shareholders' equity. \\
ROI & Return on Investment. Operating income divided by invested capital. \\

\end{longtable}
}

Table~\ref{tab:balance_features} shows
the balance sheet information used for the experiments together with a brief
explanation.

\begin{table}[hbtp]
\centering
\caption{
Description of financial ratios and growth indicators used by \citet{Barboza2017}.
}
\label{tab:financial_indicators}
\begin{adjustbox}{max width=\textwidth}
{\scriptsize
\begin{tabular}{llp{0.65\textwidth}}
\toprule
\textbf{ID} & \textbf{Name} & \textbf{Description} \\
\midrule
X1 & Liquidity & Net working capital divided by total assets. The ratio measures short-term financial health, normalized by firm size. \\
X2 & Profitability & Retained earnings divided by total assets. Reflects the cumulative profits reinvested in the business. \\
X3 & Productivity & Earnings Before Interest and Taxes (EBIT) divided by total assets. Captures the firm’s core operating profitability. \\
X5 & Asset Turnover & Sales divided by total assets. Measures the efficiency with which a firm generates revenue from its asset base. \\
OM & Operating Margin & EBIT divided by sales. Represents the percentage of revenue remaining after direct operating costs. \\
GA & Asset Growth & Annual change in total assets, indicating the pace of expansion or contraction of the company’s resource base. \\
GS & Sales Growth & Annual percentage change in sales, reflecting top-line expansion or decline. \\
GE & Employee Growth & Annual change in the number of employees, often associated with shifts in a company’s financial condition. \\
CROE & Change in Return on Equity & Variation in ROE over time. A positive change suggests improving profitability, while a decline may indicate deteriorating financial health. \\
\bottomrule
\end{tabular}
}
\end{adjustbox}
\end{table}

Table \ref{tab:financial_indicators} reports the financial ratios 
included in our analysis and introduced by \citet{Barboza2017}. 
We use the same indicators, with the exception of X4 and CPB (change in
price-to-book ratio), as those
require data from the market, which are not available in our dataset.
%
%
%
{
\scriptsize
\begin{longtable}{p{4cm} p{4.5cm} p{6cm}}
\caption{Description of the features included in the Credit Register (CR) and AnaCredit datasets. Similar features are reported on the same row based on standardized mappings.}
\label{tab:credit_features} \\

\toprule
\textbf{CR ID} & \textbf{AnaCredit ID} & \textbf{Description} \\
\midrule
\endfirsthead

\multicolumn{3}{c}%
{{\bfseries \tablename\ \thetable{} -- continued from previous page}} \\
\toprule
\textbf{CR ID} & \textbf{AnaCredit ID} & \textbf{Description} \\
\midrule
\endhead

\midrule
\multicolumn{3}{r}{{Continued on next page}} \\
\endfoot

\bottomrule
\endlastfoot

grantedAmount & grantedAmount & Total granted / contractual amount of loans \\
\addlinespace
usedAmount & usedAmount & Total used amount of loans \\
\addlinespace
availableAmount & availableAmount & Margins / Total available amount for the firm \\
\addlinespace
arrears & arrears & Past due / Arrears (amount not returned before deadline) \\
\addlinespace
amount(guaranteed) & amount(guaranteed) & Amount of loans protected by collateral / guarantee \\
\addlinespace
defaultClassification \newline (firm) & defaultClassification \newline
(firm) & Bank's default classification for the firm, based on the
individual bank's credit assessment\\
\addlinespace
purposeOfLoan & purposeOfLoan & Purpose of the loan (e.g., import/export, real estate, etc.) \\
\addlinespace
typeOfInstrument & typeOfInstrument & Type of credit instrument / activity (e.g., overdrafts, finance leases) \\
\addlinespace
numberOfCredits & numberOfCredits & Number of occurrences / credits \\
\addlinespace
unlikelyToPayAmount & & Amount of loans classified as unlikely to pay \\
\addlinespace
creditQuality & & Credit quality (bank classification: 0=OK, 1=bad situation) \\
\addlinespace
averageUsedAmount & & Average amount of used loans \\
\addlinespace
overdraftAmount & & Overdraft amount (used minus granted) \\
\addlinespace
defaultClassification \newline (system) & & System-wide default
classification for the firm, reflecting the system-level classification
derived from all individual banks' credit assessments\\
\addlinespace
defaultClassification \newline (bank) & & Single bank default
classification for the firm, based on the individual bank's credit
assessment\\
\addlinespace
usedAmount \newline (badClassification) & & Used amount with a bad bank classification \\
\addlinespace
typeOfClassification \newline (badClassification) & & Classification related to bad used amount \\
\addlinespace
pastDueAmount(long) & & Problematic loans / Long-term past due \\
\addlinespace
newContractsAmount & & Amount of loans with new contractual conditions \\
\addlinespace
lostAmount & & Lost amount that the bank cannot recover \\
\addlinespace
value(guarantee) & & Value of the protection/guarantee \\
\addlinespace
currency & & Currency of the loan (Euro vs Other) \\
\addlinespace
residualDuration & & Residual duration of the loan \\
\addlinespace
duration & & Total duration of the loan \\
\addlinespace
typeOfLoan & & Type of loan (specific internal codes) \\
\addlinespace
typeOfGuarantee & & Type of guarantee (e.g., Personal, Real Estate) \\
\addlinespace
transferredCreditType & & Code indicating acquired or sold credits to third parties \\
\addlinespace
& transferredAmount & Transferred amount (numeric value) \\
\addlinespace
& defaultClassification \newline (someLoans)& Default classification for some of the firm's loans \\
\addlinespace
& \pd & Probability of default (\pd) assessed by the bank \\
\addlinespace
& defaultClassification \newline (fromBankofItaly) & Default classification calculated by the Bank of Italy (ICAS) \\
\addlinespace
& costAmount & Value connected with the amounts of cost of the loans \\
\addlinespace
& interestRate & Interest costs / rate of the loans \\
\addlinespace
& amortizationPlan & Presence or absence of an amortization plan \\
\addlinespace
& stockOrFlow & Indicator for stock or flow \\
\addlinespace
& stateOfLegalProceedings & State of legal proceedings \\
\addlinespace
& typeOfInterestRate & Type of interest rate (e.g., Fixed, Variable, Mixed) \\
\end{longtable}
}

In Table  \ref{tab:credit_features} we can see the features 
related to credit information. The features that belong to \DatasetCredit 
are on the left, the variables in \DatasetAnaCredit on the right.
Features that are on the same line represent the same information.


\subsection{Firm Attributes}
\label{app:attributes}
 
The variables available in this dataset are ‘ATECO\_CTP’, ‘PVAFF’, ’SETCON’, 
‘DIM\_IMP’, and ‘Years\_in\_business’. The feature ‘Years\_in\_business’ is 
computed as the difference between the reference year of the balance sheet 
and ‘IMP\_DT\_INI\_ATT’, which represents the date the firm officially 
started its business activities, i.e., (Years\_in\_business = Year - IMP\_DT\_INI\_ATT).
\begin{itemize}
    \item ATECO\_CTP represents the classification system adopted by the 
    Italian National Institute of Statistics (ISTAT) to categorize all economic activities in Italy. 
    \item PVAFF represents the \textit{Province}, which is a geographical location. In the Italian administrative framework a \textit{Province} is a second-level administrative division. 
    \item  SETCON represents an economic activity sector. It indicates a subset of firms that 
    perform similar activities and produce related goods or services within the economy.
    \item DIM\_IMP represents the size of the company. Firm size refers to the scale of a 
    company’s operations, typically measured through indicators such as employment or
    turnover.
\end{itemize}

\section{Handling Missing Values}
\label{app:preprocessing}
\label{app:imputing}




The presence of missing values may affect significantly the models'
performance:
Indeed, \citet{FlorezLopez2010}, who studied how missing data may influence statistical
models on consumer credit scoring, shows that the absence of
information can introduce a bias and deteriorate the model performance,
suggesting machine-learning algorithms for imputing missing values.
Yet, data involved in bankruptcy and default prediction, especially in
accounting reports, suffer from this problem for a variety of reasons.
Often data may not be
present because of errors but in most cases data are missing simply because, based on their
type, firms may not be obliged to collect or report some data.
%
%
In general, public companies are required to report more information
than private companies. As we will see later, this missing information
can create bias in our dataset.

Considering that most machine-learning algorithms cannot directly 
process missing values, correctly
handling missing values becomes crucial. 
\emph{Data
imputation} refers to statistical or ML approaches for replacing
missing, unknown, or unusable data points with estimated or calculated
values.
An explicit imputation strategy before model training is therefore needed
in most cases.
There are several ways to impute missing values, the simplest of which
are:
\begin{itemize}
    \item \textbf{Median imputation:} Replaces missing observations with the 
    median value of the corresponding feature calculated from the training set. 
    \item \textbf{Listwise deletion:} Excludes any observation 
    containing at least one missing value \cite{Barboza2017}. 
    \item \textbf{Forward fill:} Propagates the last available 
    historical value forward to replace subsequent missing entries. 
    This technique is effective in longitudinal and financial 
    datasets \cite{Shumway2001}, as a firm's most recent past 
    disclosure constitutes a proxy for its current unobserved state.
\end{itemize}

What imputation technique to use depends on the nature of the missing
data. 
This brings us to the concept of the hypothesis of \emph{missing
completely at random} (MCAR), which states that the likelihood of a data
point being missing is completely independent of both the observed data
and the unobserved values. In other words, data are missing
purely at random, with no systematic pattern or underlying cause.
If the MCAR hypothesis is satisfied, then simple
correction strategies are effective; otherwise, we need to be more
careful, as we discuss next.

Given that our objective is
to develop an algorithm that is widely
applicable to a broad ecosystem of firms,
we need a sound approach for
handling missing values. 
In this context, applying the row-deletion
approach can introduce a selection bias; for instance, 
there is a risk of retaining only large firms in the final dataset because they have
stricter accounting regulations than small and medium enterprises
(SMEs), which dominate the Italian economic landscape.

The last point of the previous paragraph is important: in the case that
companies are not required to report all values---as in the nonpublic
companies of our dataset, which form the largest percentage of
companies---a company that is struggling in a given area may decide to omit
reporting a given negative value. This can introduce a strong bias
because missing values are correlated with low financial standing. As a result,
a simple listwise deletion will remove disproportionately more
low-performing companies, leading to a biased dataset and to
underperforming models. 


Next, we explore the missing values within the datasets, 
beginning with an assessment of their overall prevalence. After that, we 
conduct a statistical analysis to identify underlying missingness 
patterns. Finally, we empirically evaluate how different strategies 
for handling missing data affect the predictive performance of machine 
learning algorithms.

\subsection{Counting Missing Values}

\begin{figure}[htb]
    \centering
    \includegraphics[width=0.9\linewidth]{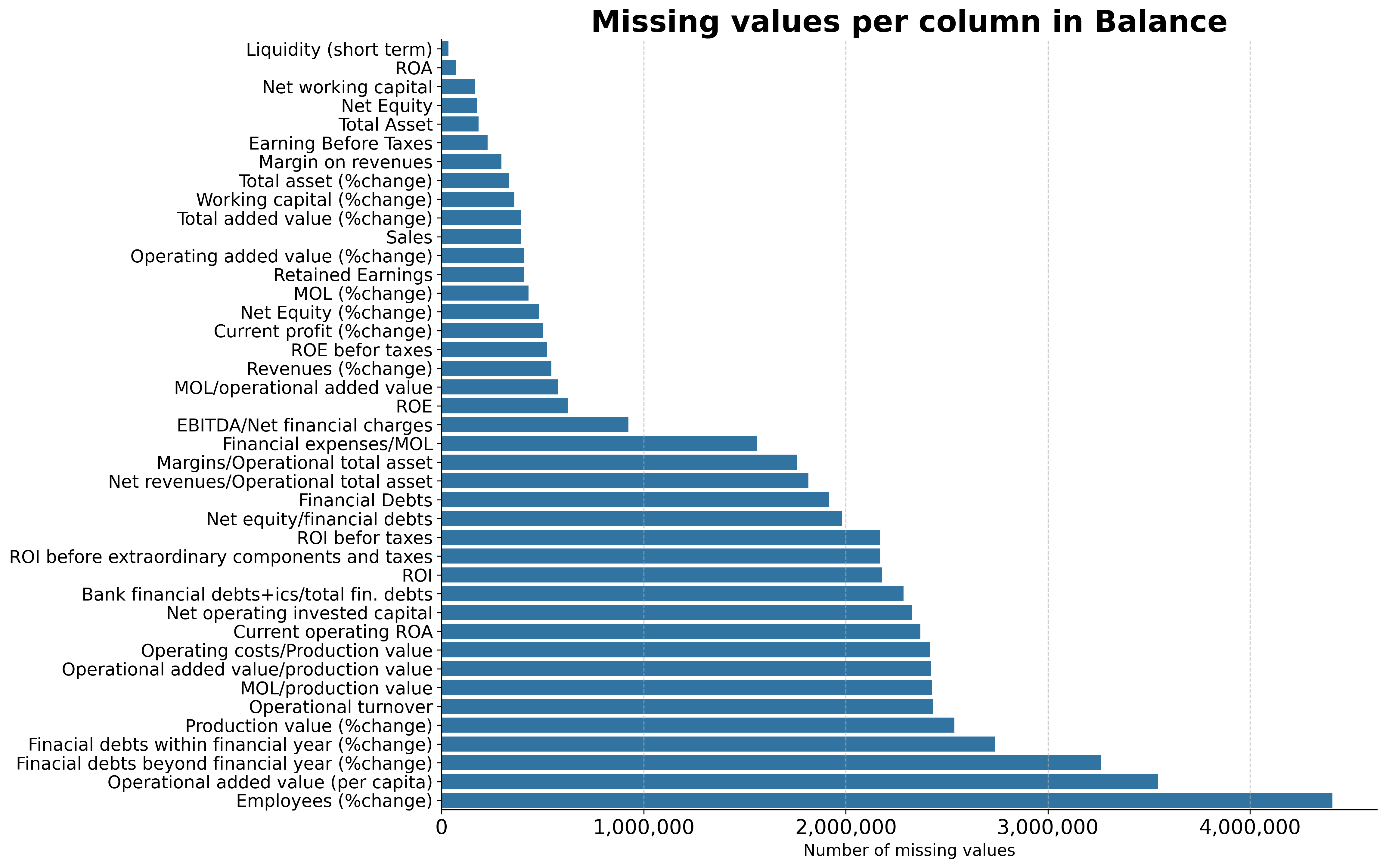}
    \caption{Number of missing values per balance-sheet feature, out of 5.5M records.}
    \label{fig:missing}
\end{figure}

Figure~\ref{fig:missing} illustrates the distribution of missing values 
across the balance-sheet features. Several variables lack data for over 
one million records, including highly predictive features identified 
by our SHAP analysis (e.g., \emph{Financial debts beyond financial year (\% change)}).
Consequently, listwise deletion is not a viable strategy, as it would result 
in a massive loss of valuable information. Furthermore, the uneven 
distribution of missingness across different features clearly indicates 
that the MCAR assumption is violated.

\begin{figure}[htb]
    \centering
    \includegraphics[width=0.9\linewidth]{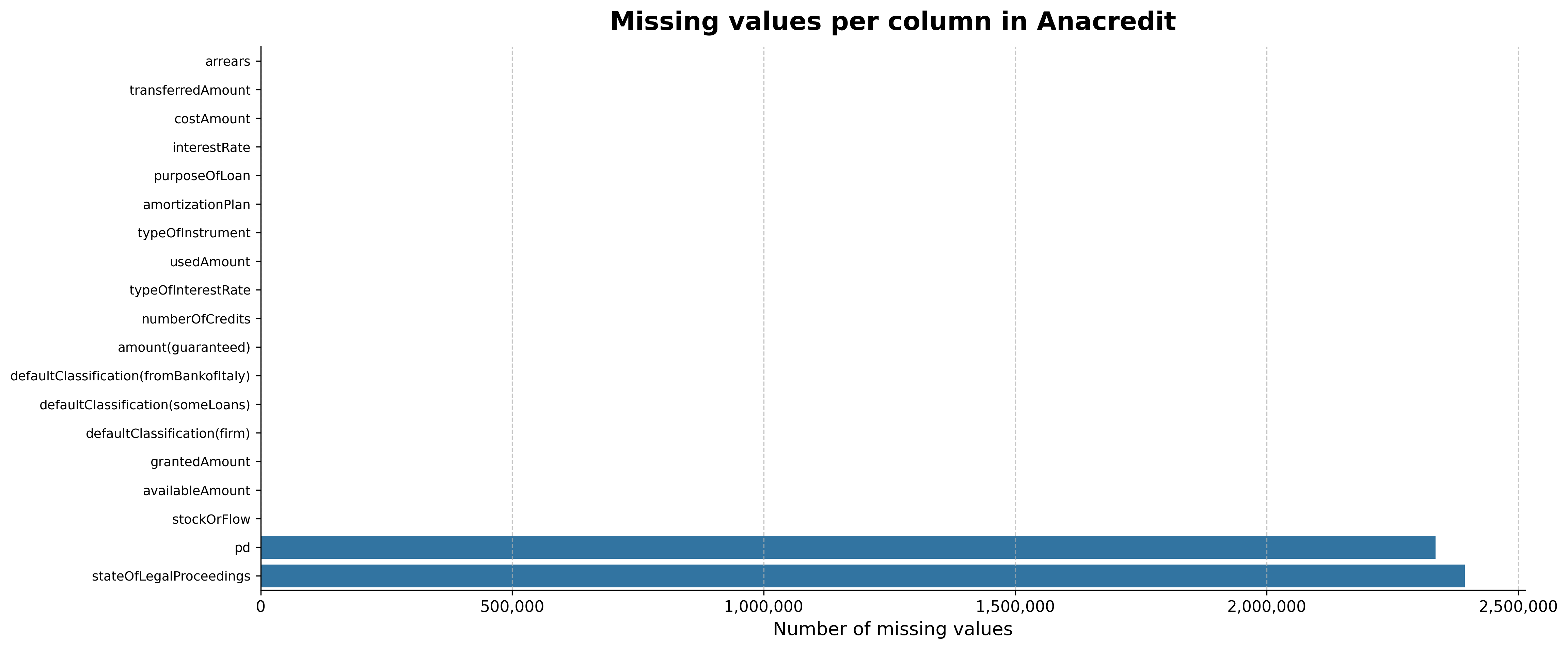}
    \caption{Number of missing values per AnaCredit feature, out of 11M records.}
    \label{fig:missing_anacredit}
\end{figure}

\begin{figure}[htb]
    \centering
    \includegraphics[width=0.9\linewidth]{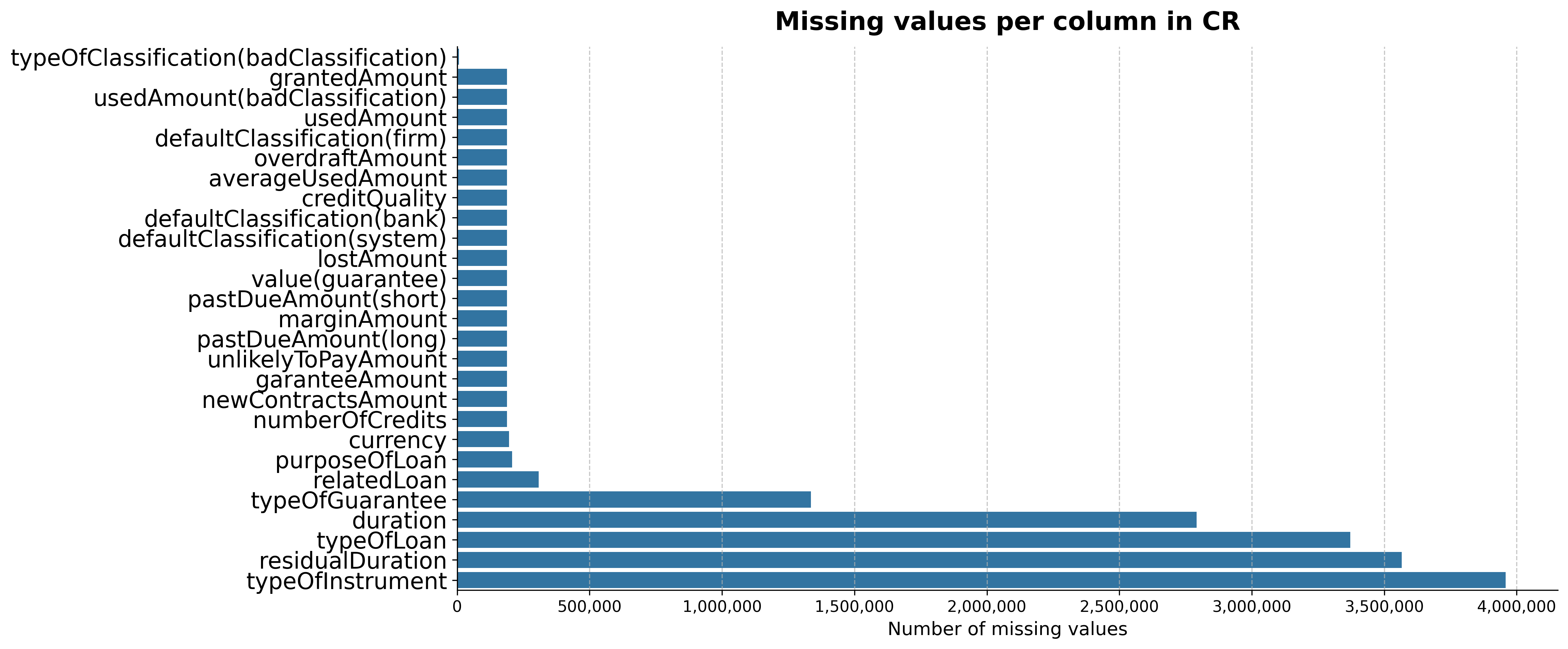}
    \caption{Number of missing values per CR (Credit Registry) feature, out of 19M records.}
    \label{fig:missing_cr}
\end{figure}


In contrast, for \DatasetCredit and \DatasetAnaCredit the situation is
different:
in Figure \ref{fig:missing_anacredit} we can observe
that
\DatasetAnaCredit has missing data only for the 
\textit{pd} and \textit{stateOfLegalProceedings} 
features (missing 2.4M out of more than 11M rows). 
Figure \ref{fig:missing_cr} shows that 
\DatasetCredit has a few thousand missing values for 
the amount features. For some features the number 
of missing values increases but reach a maximum of 
4M out of the 19M total rows.

Some studies, such as \citet{Barboza2017}, 
rely on listwise deletion; yet their scope is strictly confined 
to public companies. Given that such companies are, in general,
legally mandated to adhere to comprehensive disclosure
standards, the amount of missing data is rather small, so a simple
strategy does not remove too much information and does not introduce
bias in the dataset.


\subsection{Statistical Analysis of the Missing Values}

We conduct a statistical analysis of missing values in
\DatasetBalanceSheet to
assess the validity of the MCAR assumption and investigate potential
associations between missingness and the target variable.
We perform Little's MCAR test~\cite{Little1988} to statistically test
whether the missing
values in the dataset follow the MCAR pattern. The test yields a p-value of $p < 0.001$,
proving that missing values are not MCAR. The null hypothesis of random missingness 
is thus rejected, establishing that a complete-case analysis would be theoretically 
unsound and statistically biased. 

%


\begin{table}[htbp]
    \centering
    \small
    \caption{Analysis of missing data patterns in balance-sheet features
    relative to Bankruptcy Risk ($Y$) and Default Risk ($Y_{cred}$).
    Each panel presents the six features with the highest Risk Gap,
    defined as the difference between the financial distress
    rate when the feature is missing and the event rate when
    it is present.}
    \label{tab:missing_analysis_balance_combined}

    \begin{subtable}{\textwidth}
        \centering
        \caption{Bankruptcy Risk ($Y$)}
        \label{tab:missing_analysis_balance_bank}
        \begin{adjustbox}{width=\textwidth, center}
        \begin{tabular}{l *{7}{r}}
            \toprule
            \textbf{Feature} & 
            \makecell[b]{\textbf{Total}\\\textbf{Miss.}} & 
            \makecell[b]{\textbf{Miss.}\\\textbf{(\%)}} & 
            \makecell[b]{\textbf{Miss. Rate}\\\textbf{Y=1 (\%)}} & 
            \makecell[b]{\textbf{Miss. Rate}\\\textbf{Y=0 (\%)}} & 
            \makecell[b]{\textbf{B. Rate}\\\textbf{(Miss.) (\%)}} & 
            \makecell[b]{\textbf{B. Rate}\\\textbf{(Present) (\%)}} & 
            \makecell[b]{\textbf{Risk Gap}\\\textbf{(Diff)}} \\
            \midrule
Net working capital & 3,341 & 0.1\% & 0.42 & 0.06 & 5.33 & 0.80 & 4.53 \\
ROE before taxes & 480,094 & 9.1\% & 50.21 & 8.80 & 4.39 & 0.44 & 3.95 \\
ROE & 578,266 & 11.0\% & 50.98 & 10.68 & 3.70 & 0.44 & 3.26 \\
MOL/operational added value & 528,733 & 10.1\% & 46.65 & 9.76 & 3.70 & 0.47 & 3.23 \\
Sales & 228,434 & 4.3\% & 14.20 & 4.27 & 2.61 & 0.72 & 1.89 \\
Financial expenses/MOL & 1,433,739 & 27.3\% & 73.21 & 26.90 & 2.14 & 0.29 & 1.85 \\
            \bottomrule
        \end{tabular}
        \end{adjustbox}
    \end{subtable}

    \vspace{0.6cm}

    \begin{subtable}{\textwidth}
        \centering
        \caption{Default Risk ($Y_{cred}$)}
        \label{tab:missing_analysis_balance_default}
        \begin{adjustbox}{width=\textwidth, center}
        \begin{tabular}{l *{7}{r}}
            \toprule
            \textbf{Feature} & 
            \makecell[b]{\textbf{Total}\\\textbf{Miss.}} & 
            \makecell[b]{\textbf{Miss.}\\\textbf{(\%)}} & 
            \makecell[b]{\textbf{Miss. Rate}\\\textbf{Y=1 (\%)}} & 
            \makecell[b]{\textbf{Miss. Rate}\\\textbf{Y=0 (\%)}} & 
            \makecell[b]{\textbf{D. Rate}\\\textbf{(Miss.) (\%)}} & 
            \makecell[b]{\textbf{D. Rate}\\\textbf{(Present) (\%)}} & 
            \makecell[b]{\textbf{Risk Gap}\\\textbf{(Diff)}} \\
            \midrule
ROE before taxes & 242,367 & 6.0\% & 23.37 & 5.52 & 10.45 & 2.19 & 8.26 \\
MOL/operational added value & 237,528 & 5.9\% & 22.25 & 5.43 & 10.15 & 2.22 & 7.93 \\
ROE & 320,401 & 7.9\% & 25.08 & 7.46 & 8.48 & 2.18 & 6.30 \\
Sales & 69,892 & 1.7\% & 5.28 & 1.63 & 8.19 & 2.59 & 5.60 \\
Margin on revenues & 88,660 & 2.2\% & 5.84 & 2.09 & 7.14 & 2.58 & 4.56 \\
Net working capital & 853 & 0.0\% & 0.05 & 0.02 & 6.92 & 2.68 & 4.24 \\
            \bottomrule
        \end{tabular}
        \end{adjustbox}
    \end{subtable}

\end{table}

To further investigate the relationship between data missingness and financial distress, 
we evaluate the prevalence of missing values across different firm conditions. Specifically, 
we compute the percentage of missing values within the subset of distressed firms and 
compare it to the corresponding rate among healthy firms. Table~\ref{tab:missing_analysis_balance_combined} 
reports this comparison for both the bankruptcy ($Y$) and default ($Y_{cred}$) targets.
The third (\emph{Miss. Rate
Y=1 (\%)}) and fourth (\emph{Miss. Rate
Y=0 (\%)})
columns represent the percentage of missing values
within distressed and healthy firms. 
Here we can observe interesting results. First, in most
cases the proportion of missing values is higher in the distressed firms.
Moreover, for the feature \textit{ROE before taxes} we can observe that 50.21\% of
bankrupted firms have this value missing, a clear difference, considering
that, in healthy firms, this value is missing in only 8.8\% of the sample.
The fifth (\emph{B. Rate (Miss.) (\%)}) and sixth 
(\emph{B. Rate (Present.) (\%)}) columns report the financial distress 
rates for firms where the given variable is missing or present. 
The column \textit{Risk Gap}, quantifies the 
difference between these two rates.
In many features the \textit{Risk Gap} is positive.
The negative ones, even if they are not reported, are close to zero. We
can conclude that the presence of missing values generally increases
the probability of financial
distress.
For example, regarding \textit{ROE before taxes}, 10.45\% of firms
missing this value default, resulting in a substantial \textit{Risk Gap}
when compared to firms where this data is present.
Similarly, \citet{daSilvaMattos2024} observe that 8\% of firms that filed for reorganization
did not present all the legally required documents and 40\% of the same firms did not provide
organized accounting information.

\subsection{Empirical Validation of Imputation Strategies}
After exploring the missing values in the 
dataset and studying them from a statistical 
point of view.
To evaluate whether the commonly used imputation strategy hurts predictive
performance by distorting feature distributions, we use 
CatBoost as a benchmark model. CatBoost natively handles missing 
values by learning an optimal default splitting direction for 
the entries with missing values during tree construction. This allows us to 
isolate the effects of our imputation strategy against a
baseline that inherently accommodates missingness. 

\begin{table}[htb]
    \centering
    \caption{Performance comparison of CatBoost across preprocessing
      strategies for the bankruptcy task. Metric values represent mean
      $\pm$ standard deviation over multiple seeds for the
      \DatasetBalanceSheet and All datasets. Statistically superior
      results are highlighted in blue. ``---'' denotes infeasible
      experiments: dropping rows with missing values resulted in the
      complete elimination of all positive class instances. }
    \label{tab:missing_values_lgbm_bankruptcy}
    \begin{adjustbox}{max width=\textwidth}
        \begin{tabular}{lcccccccc}
            \toprule
            & \multicolumn{4}{c}{\textbf{Balance}} & \multicolumn{4}{c}{\textbf{All}} \\
            \cmidrule(lr){2-5} \cmidrule(lr){6-9}
            \textbf{Preprocessing} & \textbf{F1} & \textbf{MCC} & \textbf{ROC-AUC} & \textbf{PR-AUC} & \textbf{F1} & \textbf{MCC} & \textbf{AUC} & \textbf{PR-AUC} \\
            \midrule
            Baseline (w\textbackslash M.) & 17.39 $\pm$ 0.22 & 16.66 $\pm$ 0.20 & 89.35 $\pm$ 0.02 & 11.92 $\pm$ 0.09 & 23.32 $\pm$ 0.28 & 23.02 $\pm$ 0.26 & 91.76 $\pm$ 0.02 & 18.55 $\pm$ 0.39\\
            Drop M. Rows & 6.03 $\pm$ 0.69 & 6.38 $\pm$ 0.76 & 82.03
	    $\pm$ 0.38 & 1.94 $\pm$ 0.41 & --- & --- & --- & --- \\
            \addlinespace
            FFill Only (w\textbackslash  M.) & 17.29 $\pm$ 0.25 & 16.37 $\pm$ 0.23 & 89.42 $\pm$ 0.04 & 11.46 $\pm$ 0.14 & 24.19 $\pm$ 0.32 & 23.55 $\pm$ 0.29 & 91.82 $\pm$ 0.06 & 17.87 $\pm$ 0.27\\
            \addlinespace
            Median I. & 17.30 $\pm$ 0.09 & 16.54 $\pm$ 0.07 & 89.26 $\pm$ 0.03 & 11.82 $\pm$ 0.09 & 22.98 $\pm$ 0.47 & 22.60 $\pm$ 0.49 & 91.59 $\pm$ 0.02 & 17.89 $\pm$ 0.47\\
            Median I. \& I. & 17.50 $\pm$ 0.14 & 16.68 $\pm$ 0.14 & 89.35 $\pm$ 0.01 & 11.84 $\pm$ 0.05 & 23.58 $\pm$ 0.24 & 23.22 $\pm$ 0.26 & 91.71 $\pm$ 0.05 & 18.03 $\pm$ 0.34\\
            \addlinespace
            FF + Median I. \& I. & 17.16 $\pm$ 0.30 & 16.21 $\pm$ 0.31 & 89.32 $\pm$ 0.05 & 11.24 $\pm$ 0.17 & 23.80 $\pm$ 0.22 & 23.16 $\pm$ 0.23 & 91.73 $\pm$ 0.05 & 17.74 $\pm$ 0.44\\
            \bottomrule
            \end{tabular}
    \end{adjustbox}
\end{table}

\begin{table}[htb]
    \centering
    \caption{Performance comparison of CatBoost across preprocessing
      strategies for the default task. Metric values represent mean
	$\pm$ standard deviation over multiple seeds for
	\DatasetBalanceSheet and All datasets. Statistically superior
	results are highlighted in blue. ``---'' denotes infeasible
	experiments: dropping rows with missing values resulted in the
	complete elimination of all positive class instances.}
    \label{tab:missing_values_lgbm_default}
    \begin{adjustbox}{max width=\textwidth}
        \begin{tabular}{lcccccccc}
            \toprule
            & \multicolumn{4}{c}{\textbf{Balance}} & \multicolumn{4}{c}{\textbf{All}} \\
            \cmidrule(lr){2-5} \cmidrule(lr){6-9}
            \textbf{Preprocessing} & \textbf{F1} & \textbf{MCC} & \textbf{ROC-AUC} & \textbf{PR-AUC} & \textbf{F1} & \textbf{MCC} & \textbf{AUC} & \textbf{PR-AUC} \\
            \midrule
            Baseline (w\textbackslash M.) & 21.62 $\pm$ 0.24 & 25.41 $\pm$ 0.21 & 88.08 $\pm$ 0.03 & 22.42 $\pm$ 0.09 & 40.20 $\pm$ 0.30 & 40.23 $\pm$ 0.28 & 94.60 $\pm$ 0.03 & 40.09 $\pm$ 0.24\\
            Drop M. Rows & 12.34 $\pm$ 0.59 & 13.24 $\pm$ 0.53 & 86.13
	    $\pm$ 0.10 & 10.05 $\pm$ 0.34 & --- & --- & --- & --- \\
            \addlinespace
            FFill Only (w\textbackslash M.) & 21.54 $\pm$ 0.15 & 25.35 $\pm$ 0.17 & 87.92 $\pm$ 0.03 & 22.27 $\pm$ 0.15 & 40.64 $\pm$ 0.00 & 40.67 $\pm$ 0.00 & 94.68 $\pm$ 0.00 & 40.49 $\pm$ 0.00\\
            \addlinespace
            Median I. & 21.65 $\pm$ 0.19 & 25.42 $\pm$ 0.16 & 87.92 $\pm$ 0.03 & 22.14 $\pm$ 0.17 & 40.07 $\pm$ 0.27 & 40.11 $\pm$ 0.25 & 94.57 $\pm$ 0.02 & 39.90 $\pm$ 0.18\\
            Median I. \& I. & 21.51 $\pm$ 0.18 & 25.23 $\pm$ 0.19 & 88.07 $\pm$ 0.06 & 22.25 $\pm$ 0.15 & 40.12 $\pm$ 0.17 & 40.17 $\pm$ 0.21 & 94.61 $\pm$ 0.02 & 39.95 $\pm$ 0.20\\
            \addlinespace
            FF + Median I. \& I. & 21.69 $\pm$ 0.26 & 25.40 $\pm$ 0.26 & 87.97 $\pm$ 0.01 & 22.28 $\pm$ 0.09 & 40.32 $\pm$ 0.50 & 40.31 $\pm$ 0.45 & 94.61 $\pm$ 0.03 & 40.02 $\pm$ 0.30\\
            \bottomrule
        \end{tabular}
    \end{adjustbox}
\end{table}

Tables \ref{tab:missing_values_lgbm_bankruptcy}
and~\ref{tab:missing_values_lgbm_default} report the performance 
comparison for the bankruptcy and default prediction tasks, 
respectively.
Notably, the ``---'' for the ``Drop M. Rows''
strategy on the ``All'' datasets indicate that the 
experiment could not be conducted. Discarding all 
rows with missing values completely eliminated the 
minority class (bankrupted or defaulted firms) from 
the sample. This highlights the severe loss 
of information caused by listwise deletion, rendering
it a completely nonviable approach in our context.
Considering \DatasetBalanceSheet, using only complete rows 
severely reduces the performance.
The empirical results show that the performance differences between native 
missing value handling (Baseline), Forward Fill, 
and Median Imputation
combined with Missingness Indicators are marginal 
across all datasets and targets. This demonstrates that explicit median imputation
coupled with indicators preserves the predictive capacity of the data without
introducing structural distortion. We can confidently extend our analysis 
to a wider pool of models that are not designed to 
natively handle missing values.

Although Forward Fill is an effective strategy for preserving the 
temporal continuity of financial records, it does not resolve all 
missing instances, particularly when historical data is entirely absent. 
Therefore, we implement a multi-stage imputation approach. First, 
we apply Forward Fill to leverage temporal dynamics; subsequently,
we use median imputation to address any remaining structural gaps. 
Finally, to retain the predictive signal associated with missing 
data, we augment the feature space by appending binary indicators 
($is\_missing$ flags)~\cite{Lipton2016}.

\section{Do We Benefit from Additional Credit Risk Indicators?}
\label{app:pds}

\DatasetAnaCredit includes the \pd reported by the banks. 
Each institution autonomously estimates this probability
using proprietary methodologies. Although the details of these 
internal calculations are not disclosed to the Bank of Italy, all 
models must strictly adhere to the European regulatory framework.
This risk indicator is leveraged by 
financial institutions during credit-granting processes.
A key question is how its inclusion strengthens our models.

\begin{table}[H]
\centering
\caption{
The best results for each metric (column) are in bold, 
and the best value considering the same dataset (with 
or without the default probability) is in blue. 
}
\label{tab:np_compare}
\begin{adjustbox}{max width=\textwidth, max totalheight=0.9\textheight}
\begin{tabular}{ll|llll|llll}
\toprule
 & \textbf{Task} & \multicolumn{4}{c}{\textbf{Bankruptcy}} & \multicolumn{4}{c}{\textbf{Default}} \\
 & \textbf{Metric} & \textbf{F1} & \textbf{MCC} & \textbf{ROC-AUC} & \textbf{PR-AUC} & \textbf{F1} & \textbf{MCC} & \textbf{ROC-AUC} & \textbf{PR-AUC} \\
\textbf{Dataset} & \textbf{Model} &  &  &  &  &  &  &  &  \\
\midrule
\multirow[m]{3}{*}{
\textbf{All (A)}} & 
\textbf{CatBoost} & \good{26.08 $\pm$ 0.25} & \good{26.49 $\pm$ 0.22} & \best{91.71 $\pm$ 0.05} & \good{17.63 $\pm$ 0.17} & \best{38.90 $\pm$ 0.14} & \best{38.10 $\pm$ 0.14} & \best{93.91 $\pm$ 0.03} & \best{36.73 $\pm$ 0.25} \\
 & 
 \textbf{LGBM} & 21.74 $\pm$ 0.27 & 21.94 $\pm$ 0.31 & 90.54 $\pm$ 0.09 & 12.71 $\pm$ 0.22 & 37.15 $\pm$ 0.21 & 36.24 $\pm$ 0.22 & 92.97 $\pm$ 0.01 & 33.57 $\pm$ 0.17 \\
 & 
 \textbf{XGB} & 12.53 $\pm$ 0.20 & 14.57 $\pm$ 0.35 & 87.61 $\pm$ 0.10 & 5.81 $\pm$ 0.04 & 33.56 $\pm$ 0.62 & 33.06 $\pm$ 0.54 & 92.13 $\pm$ 0.11 & 25.00 $\pm$ 2.99 \\
\cline{2-10}
\multirow[m]{3}{*}{\textbf{All (A) (w\textbackslash o PD)}} & 
\textbf{CatBoost} & \best{26.14 $\pm$ 0.25} & \best{26.55 $\pm$ 0.26} & \good{91.68 $\pm$ 0.06} & \best{17.65 $\pm$ 0.13} & \good{38.33 $\pm$ 0.22} & \good{37.40 $\pm$ 0.24} & \good{93.41 $\pm$ 0.03} & \good{35.62 $\pm$ 0.29} \\
 & \textbf{LGBM} & 21.69 $\pm$ 0.29 & 21.87 $\pm$ 0.37 & 90.46 $\pm$ 0.03 & 12.79 $\pm$ 0.20 & 36.30 $\pm$ 0.24 & 35.29 $\pm$ 0.26 & 92.21 $\pm$ 0.07 & 32.40 $\pm$ 0.34 \\
 & \textbf{XGB} & 12.56 $\pm$ 0.27 & 14.58 $\pm$ 0.41 & 87.62 $\pm$ 0.06 & 5.81 $\pm$ 0.06 & 33.15 $\pm$ 1.03 & 32.41 $\pm$ 1.04 & 91.24 $\pm$ 0.17 & 23.86 $\pm$ 2.97 \\
\midrule
\multirow[m]{3}{*}{
\textbf{All}} & \textbf{CatBoost} & 26.29 $\pm$ 0.24 & 26.73 $\pm$ 0.30 & \bestb{91.81 $\pm$ 0.03} & 17.97 $\pm$ 0.08 & \bestb{41.46 $\pm$ 0.22} & \bestb{40.78 $\pm$ 0.22} & \bestb{94.68 $\pm$ 0.04} & \bestb{40.05 $\pm$ 0.12} \\
 & \textbf{LGBM} & 21.67 $\pm$ 0.25 & 21.91 $\pm$ 0.28 & 90.56 $\pm$ 0.05 & 12.74 $\pm$ 0.15 & 39.39 $\pm$ 0.42 & 38.51 $\pm$ 0.41 & 93.74 $\pm$ 0.03 & 36.53 $\pm$ 0.17 \\
 & \textbf{XGB} & 12.67 $\pm$ 0.30 & 14.79 $\pm$ 0.52 & 87.72 $\pm$ 0.04 & 5.82 $\pm$ 0.08 & 36.24 $\pm$ 0.70 & 35.77 $\pm$ 0.65 & 93.09 $\pm$ 0.16 & 27.64 $\pm$ 3.25 \\
\cline{2-10}
\multirow[m]{3}{*}{\textbf{All (w\textbackslash o PD)}} & 
\textbf{CatBoost} & \bestb{26.65 $\pm$ 0.33} & \bestb{27.10 $\pm$ 0.34} & \good{91.79 $\pm$ 0.03} & \bestb{18.22 $\pm$ 0.19} & 41.08 $\pm$ 0.17 & 40.27 $\pm$ 0.18 & 94.36 $\pm$ 0.02 & 39.21 $\pm$ 0.37 \\
 & \textbf{LGBM} & 21.65 $\pm$ 0.15 & 21.87 $\pm$ 0.17 & 90.50 $\pm$ 0.04 & 12.71 $\pm$ 0.17 & 39.07 $\pm$ 0.27 & 38.11 $\pm$ 0.28 & 93.39 $\pm$ 0.04 & 36.38 $\pm$ 0.15 \\
 & \textbf{XGB} & 12.54 $\pm$ 0.33 & 14.62 $\pm$ 0.61 & 87.66 $\pm$ 0.09 & 5.82 $\pm$ 0.04 & 36.06 $\pm$ 0.70 & 35.36 $\pm$ 0.70 & 92.61 $\pm$ 0.14 & 27.24 $\pm$ 3.35 \\
\bottomrule
\end{tabular}
\end{adjustbox}
\end{table}

Table~\ref{tab:np_compare} compares the models' performance with and
without this indicator. Including the feature \pd improves predictive
performance on the default prediction task. However, comparing its
incremental predictive value when using only the \DatasetAnaCredit
(\textbf{All (A)}) with that when using all data sources (\textbf{All})
reveals that the improvement is smaller in the latter case. This may
be attributed to the models' ability to infer similar information from
other features. In contrast, for bankruptcy prediction, the
performance improvement resulting from the inclusion of \pd is
negligible.

\section{Why Do Advanced Models Struggle on This Dataset?}
\label{app:advanced_drawbacks}

Many recent models are not even able to match the performance
of CatBoost. One possible explanation for the slight performance degradation observed 
in the AutoML ensembles lies in their hyperparameter optimization procedure. 
Both AutoGluon and FLAML typically rely on randomly sampled validation sets 
to evaluate candidate models and ensemble configurations. However, in 
temporal prediction tasks such as default and bankruptcy forecasting, 
random splits may not be the ideal methodology to select the validation split. 
Consequently, the models selected during the optimization process may 
not generalize to future observations.

Among the deep learning approaches, TabM and RealMLP deliver competitive results, 
outperforming XGBoost and simple MLP on most metrics. 
Although these results do not surpass CatBoost, 
they demonstrate that recent deep learning architectures for tabular data can 
achieve robust predictive performance.

In contrast, the tabular foundation models TabPFN and TabICL perform substantially
worse than CatBoost. One possible 
explanation is the scale of the datasets considered in this study. While tabular
foundation models have shown promising results on small and medium-sized datasets, 
their effectiveness may decrease when applied to larger datasets \cite{Hollmann2023}.


\section{Testing datasets on the same years}
\label{app:data_years}

\DatasetAnaCredit is available only from 2018, as opposed to the rest
of the data sources, which
are available from 2010 on. Therefore, including the \DatasetAnaCredit in the 
experiment reduces the number of years available, also changing the years 
used for training and for testing. To have a fair comparison between
different data-source combinations we study the models' performance
working on the same set of years, that is, from 2018 onwards.


\begin{table}[htb]
\centering
\caption{F1, MCC, ROC-AUC, and PR-AUC scores of the CatBoost model trained on
different datasets for default and bankruptcy prediction. The notation ``(2018)''
indicates that the model was trained exclusively on data from 2018 onwards. 
Additionally, datasets marked with an asterisk (*) include the Anacredit dataset, 
which is only available starting from 2018. The best-performing value for each 
metric is highlighted in bold with a blue background, whereas values within one 
standard deviation of the best result are shaded in grey.}
\label{tab:after_2018_catboost_results}
\small
\setlength{\tabcolsep}{6pt}
\begin{adjustbox}{max width=\textwidth}
\begin{tabular}{c cccc | cccc}
\toprule
 & \multicolumn{4}{c}{\textbf{Bankruptcy}} & \multicolumn{4}{c}{\textbf{Default}} \\
\cmidrule(lr){2-5} \cmidrule(lr){6-9}
\textbf{Dataset} & \textbf{F1} & \textbf{MCC} & \textbf{ROC-AUC} & \textbf{PR-AUC} & \textbf{F1} & \textbf{MCC} & \textbf{ROC-AUC} & \textbf{PR-AUC} \\
\midrule
\textbf{B} & 19.79 $\pm$ 0.14 & 20.29 $\pm$ 0.14 & 89.48 $\pm$ 0.01 & 11.47 $\pm$ 0.08 & 26.43 $\pm$ 0.14 & 26.42 $\pm$ 0.16 & 88.13 $\pm$ 0.04 & 22.59 $\pm$ 0.10 \\
\textbf{B (2018)} & 21.75 $\pm$ 0.30 & 21.80 $\pm$ 0.38 & 90.55 $\pm$ 0.07 & 13.24 $\pm$ 0.16 & 29.32 $\pm$ 0.22 & 28.30 $\pm$ 0.21 & 89.32 $\pm$ 0.05 & 24.98 $\pm$ 0.17 \\
\textbf{R} & 18.93 $\pm$ 0.19 & 19.01 $\pm$ 0.18 & 87.67 $\pm$ 0.03 & 10.55 $\pm$ 0.04 & 20.33 $\pm$ 0.15 & 20.53 $\pm$ 0.17 & 84.03 $\pm$ 0.02 & 15.01 $\pm$ 0.13 \\
\textbf{R (2018)} & 20.63 $\pm$ 0.19 & 20.26 $\pm$ 0.24 & 88.85 $\pm$ 0.04 & 11.70 $\pm$ 0.23 & 22.33 $\pm$ 0.46 & 22.01 $\pm$ 0.45 & 85.35 $\pm$ 0.06 & 16.70 $\pm$ 0.10 \\
\textbf{B+R} & 19.92 $\pm$ 0.23 & 20.41 $\pm$ 0.25 & 89.55 $\pm$ 0.03 & 11.45 $\pm$ 0.17 & 26.51 $\pm$ 0.21 & 26.48 $\pm$ 0.19 & 88.18 $\pm$ 0.02 & 22.71 $\pm$ 0.08 \\
\textbf{B+R (2018)} & 22.04 $\pm$ 0.44 & 22.22 $\pm$ 0.54 & 90.61 $\pm$ 0.02 & 13.34 $\pm$ 0.25 & 29.53 $\pm$ 0.26 & 28.50 $\pm$ 0.26 & 89.44 $\pm$ 0.02 & 25.39 $\pm$ 0.10 \\
\hline
\textbf{C} & 6.96 $\pm$ 0.08 & 7.77 $\pm$ 0.09 & 76.66 $\pm$ 0.03 & 5.49 $\pm$ 0.05 & 20.18 $\pm$ 0.13 & 24.61 $\pm$ 0.16 & 87.79 $\pm$ 0.02 & 23.90 $\pm$ 0.11 \\
\textbf{C (2018)} & 11.71 $\pm$ 0.29 & 12.21 $\pm$ 0.29 & 78.74 $\pm$ 0.03 & 8.00 $\pm$ 0.08 & 30.86 $\pm$ 0.31 & 30.30 $\pm$ 0.34 & 88.68 $\pm$ 0.03 & 26.55 $\pm$ 0.28 \\
\hline
*\textbf{A} & 15.74 $\pm$ 0.65 & 15.71 $\pm$ 0.62 & 81.49 $\pm$ 0.07 & 10.59 $\pm$ 0.47 & 30.61 $\pm$ 0.11 & 29.21 $\pm$ 0.10 & 89.32 $\pm$ 0.04 & 24.84 $\pm$ 0.19 \\
\hline
\textbf{B+R+C} & 20.13 $\pm$ 0.25 & 20.64 $\pm$ 0.27 & 90.01 $\pm$ 0.03 & 11.80 $\pm$ 0.18 & 35.57 $\pm$ 0.20 & 35.86 $\pm$ 0.20 & 93.47 $\pm$ 0.02 & 34.52 $\pm$ 0.18 \\
\textbf{B+R+C (2018)} & 22.43 $\pm$ 0.35 & 22.69 $\pm$ 0.45 & 91.03 $\pm$ 0.04 & 13.90 $\pm$ 0.20 & 40.20 $\pm$ 0.14 & 39.32 $\pm$ 0.15 & 94.17 $\pm$ 0.04 & 38.11 $\pm$ 0.36 \\
\hline
*\textbf{B+R+A} & 22.41 $\pm$ 0.17 & 22.62 $\pm$ 0.22 & 90.98 $\pm$ 0.05 & 14.10 $\pm$ 0.22 & 38.59 $\pm$ 0.38 & 37.87 $\pm$ 0.39 & 93.84 $\pm$ 0.04 & 36.37 $\pm$ 0.28 \\
\hline
\textbf{All (C)} & 22.93 $\pm$ 0.05 & 23.64 $\pm$ 0.09 & 90.81 $\pm$ 0.04 & 14.36 $\pm$ 0.07 & 35.14 $\pm$ 0.18 & 35.80 $\pm$ 0.17 & 93.46 $\pm$ 0.04 & 34.68 $\pm$ 0.08 \\
\textbf{All (C) (2018)} & \good{26.21 $\pm$ 0.32} & \good{26.57 $\pm$ 0.28} & 91.75 $\pm$ 0.03 & 17.61 $\pm$ 0.34 & 40.92 $\pm$ 0.29 & 40.00 $\pm$ 0.30 & 94.21 $\pm$ 0.03 & 38.54 $\pm$ 0.20 \\
\hline
*\textbf{All (A)} & \good{26.28 $\pm$ 0.15} & \good{26.68 $\pm$ 0.23} & 91.71 $\pm$ 0.03 & 17.68 $\pm$ 0.23 & 39.03 $\pm$ 0.22 & 38.25 $\pm$ 0.23 & 93.93 $\pm$ 0.06 & 36.70 $\pm$ 0.26 \\
\hline
*\textbf{All} & \bestb{26.29 $\pm$ 0.24} & \bestb{26.73 $\pm$ 0.30} & \bestb{91.81 $\pm$ 0.03} & \bestb{17.97 $\pm$ 0.08} & \bestb{41.46 $\pm$ 0.22} & \bestb{40.78 $\pm$ 0.22} & \bestb{94.68 $\pm$ 0.04} & \bestb{40.05 $\pm$ 0.12} \\
\bottomrule
\end{tabular}
\end{adjustbox}
\end{table}

Table~\ref{tab:after_2018_catboost_results} reports the CatBoost 
performance across all datasets and time periods. Notably, performance 
increases across all datasets when excluding older data, 
suggesting that earlier information can actually degrade predictive 
accuracy. 
Additionally, comparing \textbf{B+R+C} with \textbf{B+R+A} 
may lead to the conclusion that \DatasetAnaCredit provides more information 
when older data are included in the model training. However, 
restricting 
the first configuration to more recent data---denoted as 
\textbf{B+R+C (2018)}---and comparing it against \textbf{B+R+A} 
eliminates the discriminative advantage of \DatasetAnaCredit over 
\DatasetCredit. Under these conditions, \DatasetCredit actually
yields slightly better results.

This phenomenon aligns with several observations in the literature~\cite{Begley1996,Altman2017,Sun2017}. 
For instance, \citet{Begley1996} note that refitting the Altman model on 
data from different years results in varying coefficient estimates.
From a broader perspective, these findings strongly support the 
branch of literature that focuses on the dynamic, nonstationary nature
of financial distress. For example, our empirical results validate the 
approach of \citet{Sun2017}, who assigns lower weights to older 
data.

Despite widespread recognition of this time-instability 
phenomenon, current literature lacks a standardized training 
and evaluation pipeline that accounts for temporal shifts to 
maximize predictive performance and ensure fair benchmarking. 
We highlight this gap as a critical direction for future research.

\section{Hyperparameter Optimization}
\label{app:hpo}

After completing the main experiments, we proceed to tune the model hyperparameters. 
We employ a chronological 
\textit{60\%--20\%--20\%} \textit{train--validation--test} split based on the 
available years. Specifically, the first 60\% of the years are assigned to the 
training set, the subsequent 20\% to the validation set, and the final 20\% 
are reserved for the test set. Once the optimal configuration is 
identified, the model is retrained on the combined training and validation 
sets.

We use Optuna~\cite{optuna_2019} for hyperparameter optimization (HPO), 
configured to maximize the \textit{MCC}. We employ the 
tree-structured Parzen estimator (TPE) sampler as proposed by \citet{Bergstra2011}, 
without any pruning strategy, and perform \emph{100 or 50 independent trials} per model. 

\begin{table}[htb]
\centering
\caption{
F1, MCC, ROC-AUC and PR-AUC scores of models trained on the “All” 
dataset under both default and optimized hyperparameter 
settings. For each task and metric, the best-performing 
result is highlighted in blue in the train-validation-test
experiments. Values within one
standard deviation of the best result are shaded in grey.
The best-performing result in each column is in bold.
}
\label{tab:hpo}
\resizebox{\textwidth}{!}{%
\begin{tabular}{lll|llll|llll}
\toprule
 &  & \textbf{Task} & \multicolumn{4}{c}{\textbf{Bankruptcy}} & \multicolumn{4}{c}{\textbf{Default}} \\
 &  & \textbf{Metric} & \textbf{F1} & \textbf{MCC} & \textbf{ROC-AUC} & \textbf{PR-AUC} & \textbf{F1} & \textbf{MCC} & \textbf{ROC-AUC} & \textbf{PR-AUC} \\
\textbf{Experiment} & \textbf{Split} & \textbf{Model} &  &  &  &  &  &  &  &  \\
\midrule
\multirow[m]{10}{*}{\textbf{HPO}} & \multirow[m]{5}{*}{Validation} & \textbf{LGBM} & 22.43$\pm$0.36 & 21.89$\pm$0.27 & 90.39$\pm$0.06 & 13.56$\pm$0.55 & 38.85$\pm$0.19 & 37.83$\pm$0.18 & 93.61$\pm$0.05 & 35.63$\pm$0.38 \\
 &  & \textbf{CatBoost} & 25.79$\pm$0.20 & 25.28$\pm$0.23 & 90.94$\pm$0.07 & 17.09$\pm$0.18 & 39.81$\pm$0.16 & 38.83$\pm$0.14 & 93.94$\pm$0.08 & 36.63$\pm$0.26 \\
 &  & \textbf{XGB} & 19.55$\pm$1.19 & 23.35$\pm$0.48 & 89.90$\pm$0.36 & 14.12$\pm$0.53 & 34.30$\pm$2.54 & 33.98$\pm$1.87 & 92.37$\pm$0.71 & 30.90$\pm$1.64 \\
 &  & \textbf{RF} & 24.11$\pm$0.38 & 23.39$\pm$0.45 & 91.16$\pm$0.16 & 15.95$\pm$0.25 & 38.56$\pm$0.19 & 37.84$\pm$0.15 & 93.85$\pm$0.04 & 36.26$\pm$0.14 \\
 &  & \textbf{MLP} & 16.49$\pm$0.35 & 15.40$\pm$0.37 & 86.76$\pm$0.31 & 9.18$\pm$0.34 & 29.04$\pm$0.00 & 28.02$\pm$0.00 & 90.45$\pm$0.00 & 19.58$\pm$0.00 \\
 \cmidrule(lr){2-11}
 & \multirow[m]{5}{*}{Test} & \textbf{LGBM} & 22.70$\pm$0.35 & 22.32$\pm$0.18 & 90.86$\pm$0.05 & 14.18$\pm$0.43 & 40.12$\pm$0.37 & 39.14$\pm$0.36 & 94.07$\pm$0.04 & 37.48$\pm$0.40 \\
 &  & \textbf{CatBoost} & \best{25.01$\pm$0.19} & \best{24.80$\pm$0.22} & \best{91.30$\pm$0.03} & \best{16.32$\pm$0.18} & \best{40.98$\pm$0.24} & \best{40.04$\pm$0.23} & 94.44$\pm$0.06 & \best{39.09$\pm$0.33} \\
 &  & \textbf{XGB} & 19.25$\pm$1.12 & 23.36$\pm$0.46 & 90.35$\pm$0.37 & 14.45$\pm$0.76 & 35.79$\pm$2.39 & 35.51$\pm$1.59 & 92.92$\pm$0.68 & 32.85$\pm$2.18 \\
 &  & \textbf{RF} & 22.51$\pm$0.31 & 21.84$\pm$0.35 & 88.41$\pm$0.67 & 13.99$\pm$0.16 & 39.37$\pm$0.30 & 38.69$\pm$0.39 & 94.04$\pm$0.12 & 37.68$\pm$0.58 \\
 &  & \textbf{MLP} & 15.43$\pm$0.71 & 14.40$\pm$0.77 & 86.82$\pm$0.47 & 8.45$\pm$0.25 & 29.70$\pm$0.00 & 28.69$\pm$0.00 & 90.91$\pm$0.00 & 21.31$\pm$0.00 \\
 \midrule
\multirow[m]{10}{*}{\textbf{D. Params.}} & \multirow[m]{5}{*}{Validation} & \textbf{LGBM} & 20.24$\pm$0.16 & 19.91$\pm$0.19 & 89.60$\pm$0.05 & 11.73$\pm$0.11 & 37.08$\pm$0.17 & 36.02$\pm$0.18 & 93.06$\pm$0.05 & 33.52$\pm$0.29 \\
 &  & \textbf{CatBoost} & 24.84$\pm$0.29 & 24.53$\pm$0.34 & 91.02$\pm$0.02 & 16.25$\pm$0.30 & 39.20$\pm$0.19 & 38.28$\pm$0.21 & 94.01$\pm$0.01 & 36.30$\pm$0.32 \\
 &  & \textbf{XGB} & 10.24$\pm$0.45 & 11.59$\pm$0.76 & 85.88$\pm$0.11 & 5.21$\pm$0.05 & 26.87$\pm$2.50 & 26.84$\pm$2.11 & 91.29$\pm$0.38 & 13.92$\pm$2.15 \\
 &  & \textbf{RF} & 22.74$\pm$0.16 & 21.78$\pm$0.17 & 90.02$\pm$0.09 & 14.89$\pm$0.09 & 38.19$\pm$0.28 & 37.27$\pm$0.29 & 92.91$\pm$0.09 & 34.69$\pm$0.20 \\
 &  & \textbf{MLP} & 10.98$\pm$1.05 & 10.04$\pm$1.36 & 75.28$\pm$1.26 & 4.07$\pm$0.38 & 10.35$\pm$1.04 & 9.05$\pm$1.07 & 80.32$\pm$0.33 & 5.72$\pm$0.25 \\
 \cmidrule(lr){2-11}
 & \multirow[m]{5}{*}{Test} & \textbf{LGBM} & 21.26$\pm$0.28 & 21.19$\pm$0.31 & 90.13$\pm$0.04 & 12.34$\pm$0.16 & 38.43$\pm$0.31 & 37.43$\pm$0.30 & 93.61$\pm$0.02 & 35.35$\pm$0.25 \\
 &  & \textbf{CatBoost} & 24.67$\pm$0.41 & 24.75$\pm$0.50 & 91.36$\pm$0.05 & 15.87$\pm$0.29 & \good{40.91$\pm$0.33} & \best{40.04$\pm$0.32} & \best{94.53$\pm$0.01} & 38.71$\pm$0.54 \\
 &  & \textbf{XGB} & 10.85$\pm$0.44 & 12.55$\pm$0.66 & 86.87$\pm$0.28 & 5.41$\pm$0.07 & 32.77$\pm$2.04 & 32.38$\pm$1.77 & 92.56$\pm$0.24 & 19.14$\pm$2.58 \\
 &  & \textbf{RF} & 22.35$\pm$0.21 & 21.47$\pm$0.21 & 90.29$\pm$0.05 & 14.35$\pm$0.09 & 39.43$\pm$0.46 & 38.56$\pm$0.46 & 93.16$\pm$0.09 & 36.46$\pm$0.30 \\
 &  & \textbf{MLP} & 10.06$\pm$0.87 & 9.22$\pm$1.15 & 76.03$\pm$1.30 & 3.80$\pm$0.31 & 10.33$\pm$0.84 & 9.07$\pm$0.86 & 81.15$\pm$0.44 & 5.78$\pm$0.29 \\
 \midrule
\multirow[m]{5}{*}{\textbf{Main Exp.}} & \multirow[m]{5}{*}{Test} & \textbf{LGBM} & 21.67$\pm$0.25 & 21.91$\pm$0.28 & 90.56$\pm$0.05 & 12.74$\pm$0.15 & 39.39$\pm$0.42 & 38.51$\pm$0.41 & 93.74$\pm$0.03 & 36.53$\pm$0.17 \\
 &  & \textbf{CatBoost} & \textbf{26.29$\pm$0.24} & \textbf{26.73$\pm$0.30} & \textbf{91.81$\pm$0.03} & \textbf{17.97$\pm$0.08} & \textbf{41.46$\pm$0.22} & \textbf{40.78$\pm$0.22} & \textbf{94.68$\pm$0.04} & \textbf{40.05$\pm$0.12} \\
 &  & \textbf{XGB} & 12.67$\pm$0.30 & 14.79$\pm$0.52 & 87.72$\pm$0.04 & 5.82$\pm$0.08 & 36.24$\pm$0.70 & 35.77$\pm$0.65 & 93.09$\pm$0.16 & 27.64$\pm$3.25 \\
 &  & \textbf{RF} & 22.91$\pm$0.39 & 22.14$\pm$0.40 & 90.53$\pm$0.03 & 14.73$\pm$0.13 & 40.30$\pm$0.28 & 39.35$\pm$0.28 & 93.43$\pm$0.06 & 37.17$\pm$0.27 \\
 &  & \textbf{MLP} & 8.68$\pm$0.71 & 7.64$\pm$0.81 & 76.25$\pm$0.53 & 3.38$\pm$0.17 & 10.08$\pm$2.40 & 9.26$\pm$2.11 & 82.46$\pm$1.30 & 6.46$\pm$0.87 \\
\bottomrule
\end{tabular}
}
\end{table}

Table~\ref{tab:hpo} compares the results across three different experimental settings: 
(1) \textit{HPO}, where models are trained on the first 60\% of the chronological data, 
tuned on the subsequent 20\% validation set, and evaluated on the final 20\% test set; 
(2) \textit{Default Parameters (D. Params.)}, which maintains the same data splitting 
but trains the models with default hyperparameters without using the validation set; 
and (3) \textit{Main Experiments (Main Exp.)}, where models are trained on the first 
80\% of the data and evaluated directly on the remaining 20\%,
without a validation split.

As expected, applying HPO consistently yields better performance on the validation set 
and, in most instances, on the test set compared to the default configurations. 
This performance gain is particularly pronounced for XGBoost and MLP, underscoring the 
high sensitivity of these algorithms to hyperparameter selection.

However, a comparison between the HPO results and the main experiments reveals a 
notable decrease in performance when a discrete validation set is held out. Although 
the HPO procedure itself is effective, the models ultimately perform 
better when the 20\% validation data is incorporated into the training set 
(as done in the main experiments).

This phenomenon can be attributed to two main factors. First, integrating the 
validation split simply provides a larger volume of training data. Second, and 
more importantly in a time-series context, the validation observations are 
temporally adjacent to the test period. Excluding this recent data from the 
training phase deprives the model of the most relevant information \cite{Altman2017}, leaving it 
more vulnerable to distribution shifts \citep{Cawley2010}. To mitigate this 
trade-off one can employ more robust temporal validation strategies, 
such as time-split cross-validation \citep{Sheridan2013}, which allow 
for hyperparameter tuning without excluding the 
most recent data from the training phase.
Although further experiments are needed, we speculate that the 
distribution shift is the primary driver for these findings, considering
the results presented in Appendix~\ref{app:data_years}.

\end{document}